\documentclass[11pt,a4paper]{isoplex-report}
\usepackage{url}
\usepackage{nicefrac}
\usepackage{tabularx}
\usepackage{etoolbox}
\bibpunct{[}{]}{,}{a}{,}{,}
\makeatletter
\let\NAT@sort\z@
\let\NAT@cmprs\z@
\let\@reportkeywords\@empty
\let\@reportnotice\@empty
\makeatother

\AtBeginEnvironment{table}{\renewcommand{\small}{\fontsize{9}{11}\selectfont}}

\NewCommandCopy\poeticsoriginalvspace\vspace
\RenewDocumentCommand{\vspace}{s m}{%
  \ifdim #2<0pt\relax
    \IfBooleanTF{#1}{\poeticsoriginalvspace*{0pt}}{\poeticsoriginalvspace{0pt}}%
  \else
    \IfBooleanTF{#1}{\poeticsoriginalvspace*{#2}}{\poeticsoriginalvspace{#2}}%
  \fi}

\NewCommandCopy\poeticsoriginaltextbf\textbf
\RenewDocumentCommand{\textbf}{m}{%
  \poeticsoriginaltextbf{#1}%
  \ifstrequal{#1}{Independent-generation interface (synthetic example).}{\nopagebreak[4]}{}%
  \ifstrequal{#1}{Eight-scenario joint-output interface (synthetic example).}{\nopagebreak[4]}{}%
}

\AtBeginDocument{}
\begingroup
  \catcode"2014=13
  \gdef—{\textemdash}
\endgroup
\catcode"2014=13\relax

\reportid{TR-001}
\reportversion{1.19}
\reportcompany{Isoplex Labs}
\reportshorttitle{Poetics: A Unified Training Framework for Generative Patient Models}
\title{Poetics: A Unified Training Framework for Generative Patient Models}
\reportsubtitle{Toward Forecasting Patient Trajectories Under Trial-Assigned Drug Regimens}
\author{\begin{minipage}{0.97\textwidth}\centering\fontsize{10.5}{14}\selectfont
Youcheng Li\textsuperscript{1,2}, Xiaoyan Liu\textsuperscript{3}, Linglong Qian\textsuperscript{4,5,2},\\
Zina Ibrahim\textsuperscript{4}, Richard J. B. Dobson\textsuperscript{4,6,8,9}, Binbin Bie\textsuperscript{7},\\
Fa Tian\textsuperscript{2}, Zhiyong Wang\textsuperscript{3*}, Binbin Su\textsuperscript{2*},\\
Min Zhang\textsuperscript{3*}, Liwei Wang\textsuperscript{1*}
\end{minipage}}
\reportaffiliation{\begin{minipage}{\textwidth}\centering\color{black}\fontsize{9}{11.3}\selectfont
\textsuperscript{1}Peking University,\quad
\textsuperscript{2}Isoplex Labs,\quad
\textsuperscript{3}Harbin Institute of Technology (Shenzhen),\quad
\textsuperscript{4}King's College London,\quad
\textsuperscript{5}King's College Hospital NHS Foundation Trust,\quad
\textsuperscript{6}University College London,\quad
\textsuperscript{7}Shenzhen Institute of Computing Sciences,\quad
\textsuperscript{8}NIHR Biomedical Research Centre,\quad
\textsuperscript{9}Health Data Research UK\\[4pt]
\textsuperscript{*}Corresponding authors
\end{minipage}}
\makeatletter\patchcmd{\maketitle}{pdfauthor={\@reportcompany}}{pdfauthor={Youcheng Li, Xiaoyan Liu, Linglong Qian, Zina Ibrahim, Richard J. B. Dobson, Binbin Bie, Fa Tian, Zhiyong Wang, Binbin Su, Min Zhang, Liwei Wang}}{}{\PackageError{poetics}{Could not set the PDF author list}{Check the report class title hook.}}\makeatother
\begin{document}

\maketitle

\begin{abstract}
A patient model for drug trials would take a participant's pretreatment history and assigned drug regimen as inputs and forecast the trajectory of a prespecified endpoint across scheduled visits. We first test whether a model can forecast from observational histories and revise its predictions when new measurements become available. \textsc{Poetics} trains a single generative patient model through state pretraining (S-PT), scenario output alignment, and outcome-based distribution optimization. In 795 UK Biobank participants, S-PT predicted 16 measurements at the next assessment with a mean continuous ranked probability score (CRPS) of 0.4688, compared with 0.7441 for carrying baseline values forward. In a separate cohort of 1,024 participants, histories including prior prescriptions supported one-year forecasts of which diagnosis and prescription categories would be recorded (macro AUROC 0.8315 versus 0.8156 for gradient boosting). The final model improved same-visit laboratory completion over the scenario-aligned reference in 512 external inpatients (CRPS reduction 0.0570, 95\% CI 0.0348--0.0805), although its nominal 90\% intervals covered only 43.78\% of observed values. We propose testing in a held-out randomized trial whether providing the assigned regimen improves individual forecasts and whether predicted differences between arms agree with observed endpoint differences over time.
\end{abstract}

\section{Introduction}

At randomization, a drug trial specifies whether a participant is to receive the investigational drug or its comparator, at the dose and schedule defined by the protocol. Consider two participants in a glucose-lowering trial with the same baseline HbA1c. One arrives after months of stable glycemia, the other after a sustained rise despite prior treatment. A trial team might ask how their HbA1c values will evolve at weeks 12 and 24 under the assigned regimen, how much variation to expect, and how an early measurement should revise the later forecast. For each participant, the pretreatment record, assigned regimen, and assessment schedule would be inputs. The model would return a distribution of plausible HbA1c trajectories across those visits.

Routine health records contain part of the evidence needed to build such a model. A dated prescription identifies a drug or drug category that a clinician prescribed. The decision can itself reflect worsening disease, and a later measurement depends in part on when clinicians chose to order it~\citep{agniel2018ehrbias}. A glucose measurement and HbA1c at the same visit capture information on different timescales~\citep{ada2026glycemic}. Learning from such observations can support a forecast under recorded care. Estimating how a different regimen would change the patient's course also requires a clearly defined alternative and comparable evidence on subsequent outcomes~\citep{hernan2025targettrial}.

We ask what a patient model can learn from records before adding a trial-assigned drug regimen as a separate input. Three tasks make the question testable. Given a baseline visit and a follow-up interval, can the model predict the distribution of measurements at a later visit? Given a clinical history that includes prior prescriptions, can it anticipate which diagnoses and prescription categories will be recorded over the next year? Once another result arrives, can the model revise its predictions for the remaining observations? Each task has a target withheld during prediction and available for scoring.

\textsc{Poetics} uses one language model for these tasks. State Pretraining (S-PT) learns from histories and observed follow-up. Scenario Output Alignment teaches the model to express several possible laboratory panels in one response. Outcome-Based Distribution Optimization uses measured values to score and refine the resulting distribution. We trained the model in UK Biobank and tested transfer of same-visit laboratory predictions to MIMIC-IV with frozen weights. The experiments identify which inputs each task used and which gains persisted after the final training stage. These observational results motivate a trial comparison in which the same pretreatment record can be evaluated with and without the assigned regimen as an input.

\section{Related Work}

\paragraph{Patient history, future measurements, and treatment strategies.}
Models trained on health records have learned representations of coded events through masked prediction~\citep{li2020behrt,rasmy2021medbert}, timeline and time-to-event prediction~\citep{wornow2023ehrshot,steinberg2024motor}, and autoregressive generation~\citep{mcdermott2023esgpt,kraljevic2024foresight,renc2024ethos,shmatko2025delphi}. Delphi-2M revises disease risks as events accrue~\citep{shmatko2025delphi}. DT-GPT forecasts clinical measurements over time~\citep{makarov2025dtgpt}. Saga conditions future clinical events and images of tumor morphology on the same patient history~\citep{li2026saga}. HealthFlux compares simulated drug effects against estimates from randomized trials~\citep{wang2026healthflux}. Here we use observed follow-up to study forecasting and updating from patient histories, then specify how trial assignments and measured outcomes could test the added value of an explicit drug-regimen input. Matched gradient boosting provides a structured-data comparator~\citep{grinsztajn2022tabular}. Medical question answering evaluates a different use of clinical language models~\citep{singhal2025medpalm2}.

\paragraph{Learning a distribution of possible measurements.}
Text and token representations have enabled language models to forecast numerical time series~\citep{gruver2023llmtime,ansari2024chronos}. Each realized follow-up panel provides only one example of what could have happened. To judge a predicted distribution, the score should account for how widely its predictions spread and whether the measurements vary together. The continuous ranked probability score (CRPS) and energy score quantify these properties for individual measurements and joint panels~\citep{gneiting2007proper}. Finite-ensemble corrections are available for independent draws~\citep{ferro2014}. Models with specialized continuous outputs can learn directly from distributional scores~\citep{gasthaus2019spline,pacchiardi2024scoring,shen2025engression}. We retain the original output head of Qwen3-14B~\citep{yang2025qwen3} for both binary clinical categories and continuous measurements, using LoRA for adaptation~\citep{hu2022lora}.

\paragraph{Optimizing forecasts against observed outcomes.}
Recent work has used outcome-based reinforcement learning to reward verifiable responses~\citep{shao2024deepseekmath,guo2025deepseekr1} and to score probabilistic forecasts against resolved events~\citep{turtel2025outcome,jeen2026reaching,damani2026beyond}. In Poetics, the feedback is a vector of laboratory values from the same visit. Each candidate response contains several possible joint panels, so a single reward can assess both the marginal distributions and the panel as a whole. This construction lets us test where improved predictions of current physiology transfer and whether they extend to measurements at a later visit.

\begin{figure*}[t]
\centering
\includegraphics[width=\textwidth]{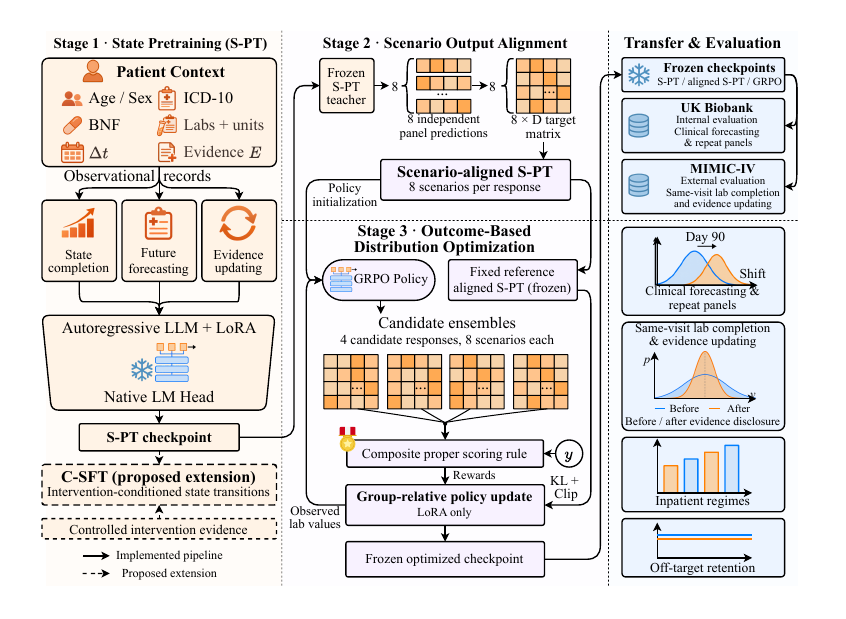}
\caption{\textbf{Poetics training and the proposed extension to trajectories under trial-assigned drug regimens.} Stage~1 learns patient state, subsequent records, and evidence updates from observational histories. Stage~2 uses eight independent draws from the frozen S-PT teacher to align the output to eight joint laboratory scenarios. Stage~3 scores those scenarios against measured laboratory values and updates the model via GRPO. The eight rows are alternative joint panels for one visit. The dashed C-SFT branch proposes learning from controlled comparisons. Given a pretreatment record and assigned drug regimen, the target would be a sequence of endpoint measurements at scheduled visits. External MIMIC-IV evaluation concerned same-visit predictions with frozen weights.}
\label{fig:method}
\end{figure*}

\section{Method}

The Poetics framework trains a model on a patient's recorded history and the findings subsequently observed in that patient's care (Fig.~\ref{fig:method}). We separate three learning problems. \textbf{State Pretraining (S-PT)} learns to recover missing observations, forecast later records, and revise forecasts when new evidence arrives. \textbf{Scenario Output Alignment} teaches the model to express a distribution as a set of joint biochemical scenarios. \textbf{Outcome-Based Distribution Optimization} uses measured laboratory values to score and refine that distribution. The final model is the checkpoint obtained after group-relative policy optimization (GRPO) in Stage~3, and its comparator is the fixed Stage~2 scenario-aligned S-PT reference. Historical prescriptions enter the observational record at the time they become available. Conditioning a forecast on a treatment strategy assigned at a common baseline would require a separate source of comparative supervision, as described in the proposed \textbf{Causality-Guided Supervised Fine-Tuning (C-SFT)} extension (Section~\ref{outlook}).

\subsection{Representing patient state from a clinical history}

At each prediction origin $t$, we specified the information available to the model, the target variables, and the time or window in which they would be measured. In this way a missing assay at the current visit, a clinical record in the coming year, and a laboratory panel at a return visit can all be expressed through the conditional model (Fig.~\ref{fig:method})
\begin{equation}
    p_{\theta}(Y \mid H_t, \Delta t, E, \tau),
\end{equation}
Here $H_t$ is the task-specific history available at $t$, $\Delta t$ is the prediction horizon, $E$ contains any additional observations disclosed for an update, and $\tau$ identifies the task. The target $Y$ is either a vector of biochemical measurements or a set of indicators for recorded diagnosis or medication categories. A prescription already issued can be part of $H_t$ in a clinical forecast, while a later prescription can be part of $Y$. A drug regimen assigned at randomization would enter separately as a baseline input in the proposed trial setting.

We serialized the admissible history and the task specification as text~\citep{makarov2025dtgpt}. Clinical entries identified the concept, its source, and its timing relative to the prediction origin. Measurements carried their names, values, and units. The prompt specified the horizon and requested outputs. The native tokenizer and language-model head were shared across tasks. The model generated the requested variables in a fixed order, conditioning each output on the prompt and the preceding outputs. For clinical categories, this order indexes variables in a response. Event timing is represented by the specified outcome window.

\subsection{Stage 1: State Pretraining (S-PT)}

Stage~1 used the observed course of care to construct three types of supervision. Measurements taken together supplied targets for state completion. Dated records and repeat assessments supplied targets for forecasting. Selected observations were then disclosed to measure how much they changed the prediction for a target that remained hidden. The clinical tasks could use prior prescriptions as evidence about prior care. Section~\ref{outlook} specifies the comparative evidence required for C-SFT.

\paragraph{State completion.}
For clinical completion, we removed every input record of the queried modality before constructing the prompt. The model inferred the presence of the requested diagnosis or medication categories from the remaining information. For biochemical completion, we hid a subset of measurements at the same visit and predicted their values from the visible panel and other inputs available for that task. In each case the conditional distribution was
\begin{equation}
    p_{\theta}(Y_t^{\mathrm{miss}} \mid H_t),
\end{equation}
where $Y_t^{\mathrm{miss}}$ comprises the withheld findings and $H_t$ contains only the information retained in the prompt.

\paragraph{Future prediction.}
Clinical forecasting began at the baseline assessment. Given the preceding clinical history, including recorded prescriptions, the model predicted whether each requested diagnosis or medication category would appear in the subsequent observation window. Biochemical forecasting used baseline biochemistry, demographic features, and the elapsed interval to the repeat assessment. Its target was the panel measured at that later visit. For both tasks we wrote the forecast over interval $\Delta t$ as
\begin{equation}
    p_{\theta}(Y_{t,\Delta t}^{\mathrm{future}} \mid H_t, \Delta t),
\end{equation}
where the clinical target $Y_{t,\Delta t}^{\mathrm{future}}$ refers to records over a window and the biochemical target refers to measurements at its specified follow-up visit. The inputs and timing associated with $H_t$ were defined separately for the two tasks.

\paragraph{Evidence updating.}
For each update we retained the same prediction target and outcome window in both conditions. We first generated a prediction from the original history, then disclosed the specified clinical records or measured assays as $E$ to obtain the paired distributions
\begin{equation}
    P_{\mathrm{before}} = p_{\theta}(Y \mid H_t, \Delta t, \tau), \qquad P_{\mathrm{after}} = p_{\theta}(Y \mid H_t, \Delta t, E, \tau).
\end{equation}
Both predictions used the same model weights. Their difference measures how the observed evidence changed a prediction for the remaining targets.

\paragraph{Joint learning of patient state.}
We mixed all three task families during training. For each example the model received a task-specific prompt and was trained to generate the observed response. We averaged the negative log likelihood over answer tokens within each example and then over the $N$ examples to obtain
\begin{equation}
    \mathcal{L}_{\mathrm{S\text{-}PT}} = -\frac{1}{N}\sum_{i=1}^{N}\frac{1}{T_i}\sum_{s=1}^{T_i}\log p_{\theta}(y_{i,s} \mid x_i, y_{i,<s}),
\end{equation}
where $x_i$ combines the record with the task specification, $y_{i,s}$ is response token $s$, and $T_i$ is the response length for example $i$.

We fitted low-rank adapters (LoRA) to the attention and feed-forward projections of Qwen3-14B~\citep{hu2022lora}. For each frozen backbone weight matrix $W_0$, the effective weights were
\begin{equation}
    W = W_0 + \frac{\alpha}{r}BA,
\end{equation}
where $A$ and $B$ parameterize a rank-$r$ update and $\alpha$ controls its scale. The backbone weights, token embeddings, and language-model head were held fixed. The fitted adapters together with the backbone define the S-PT checkpoint.

\subsection{Stage 2: Scenario Output Alignment}

S-PT produces one biochemical vector per response. To score a set of plausible panels jointly, we first taught the model to generate the whole set in one response. For each training prompt, the frozen S-PT teacher produced $M$ independent vectors for the same $D$ requested measurements. We arranged those predictions into an $M \times D$ matrix and used it as the response target. The measured values of the hidden assays were withheld throughout this stage.

Each row describes a possible panel for the same patient at the same target visit. The row index distinguishes alternative outcomes at that visit. Generating the matrix autoregressively allows self-attention to represent relationships among analytes within a row and dispersion across rows. The empirical predictive distribution for one complete response is
\begin{equation}
    \hat{P} = \frac{1}{M}\sum_{m=1}^{M}\delta_{y^{(m)}},
\end{equation}
where $y^{(m)}$ is the joint biochemical vector in row $m$ and $\delta_{y^{(m)}}$ is a unit point mass at that vector. We saved the resulting checkpoint as the fixed scenario-aligned S-PT reference and used a copy to initialize Stage~3.

\subsection{Stage 3: Outcome-Based Distribution Optimization}

In Stage~3 the measured values for the hidden laboratory targets supplied direct supervision. We used group-relative policy optimization (GRPO)~\citep{shao2024deepseekmath} to refine the distribution of possible panels conditional on the observed patient information.

For each candidate response we compared its empirical distribution $\hat{P}$ with the patient's observed vector $y$. The continuous ranked probability score (CRPS) evaluated each assay's marginal distribution, and the energy score (ES) evaluated the joint distribution over assays~\citep{gneiting2007proper}. We converted these losses into a reward by taking their negative weighted sum,
\begin{equation}
    R(\hat{P}, y) = -\left[\lambda\frac{1}{D}\sum_{j=1}^{D}\mathrm{CRPS}(\hat{P}_j, y_j) + (1-\lambda)\mathrm{ES}(\hat{P}, y)\right].
\end{equation}
Here $D$ is the number of requested measurements, and ES is normalized by $\sqrt{D}$. Both terms compare distance to the observed value with dispersion among predictions~\citep{gneiting2007proper}. A complete response defines an equally weighted distribution over $M$ points, with denominator $2M^2$ in its pairwise dispersion term. The model generates the rows conditionally within that response, so this objective rewards a well-spaced finite approximation to the conditional distribution. For panels sampled independently in separate responses, we instead used the fair ensemble denominator $2M(M-1)$~\citep{ferro2014}. Comparisons were matched within each sampling protocol.

For each patient input the current policy generated a group of $G$ candidate responses. In GRPO~\citep{shao2024deepseekmath}, we centered their rewards within the group, then divided by the root mean square of the centered rewards across the training batch. Each token in response $g$ received the resulting response-level advantage $\hat{A}_g$. This advantage enters the clipped probability-ratio objective
\begin{equation}
    \mathcal{J}(\theta) = \mathbb{E}\left[\frac{1}{G}\sum_{g=1}^{G}\frac{1}{T_g}\sum_{s=1}^{T_g}\left\{\min\!\left(\rho_{g,s}\hat{A}_g,\;\mathrm{clip}(\rho_{g,s}, 1-\epsilon, 1+\epsilon)\hat{A}_g\right) - \beta K_{g,s}\right\}\right],
\end{equation}
where $T_g$ is the length of response $g$, $\rho_{g,s}$ is the ratio of updated to sampling-policy token probabilities, and $\epsilon$ sets the clipping threshold. The coefficient $\beta$ controls the penalty $K_{g,s}$ for departure from the fixed scenario-aligned S-PT reference. We estimated this penalty from the sampled token as
\begin{equation}
    K_{g,s} = \exp(l_{\mathrm{ref}} - l_{\theta}) - (l_{\mathrm{ref}} - l_{\theta}) - 1,
\end{equation}
where $l_{\mathrm{ref}}$ and $l_{\theta}$ are token log probabilities under the reference and current policies, respectively. We sampled fresh responses for each update and trained only the LoRA parameters. This yielded the final model.

\subsection{Predictive inference}

All inference used fixed model weights. Under independent biochemical generation, we drew 16 responses, each containing one possible panel. For clinical tasks we drew eight ancestral category sequences. The marginal probability that a diagnosis or medication category would be recorded was the average of its conditional probability across the sampled preceding categories in the output sequence. Under the native eight-scenario protocol, both the scenario-aligned S-PT reference and the final model returned $M$ joint biochemical panels per response. We sampled two responses per input, scored each distribution separately, and averaged the two scores.

\section{Experimental Setup}
\label{sec:setup}

\subsection{Datasets and cohort construction}

We developed the model and evaluated its clinical and biochemical predictions in UK Biobank~\citep{sudlow2015ukbiobank}. For clinical tasks we linked demographics and baseline biochemistry to England TPP primary-care records, hospital diagnoses, and self-reported conditions and medications. Histories extended 3,652 days before baseline and retained up to 128 records per participant. Selection by training-set frequency yielded 64 three-character ICD-10 diagnosis categories and 64 six-digit BNF prescription categories. We dated prescriptions by issue and baseline self-reports at day zero. The biochemical panel comprised 16 routine analytes.

All partitions were assigned at the participant level across tasks. The clinical partitions contained 20,516 training, 3,000 tuning, and 5,000 development participants. We drew fixed subsets of 1,024 for the primary clinical evaluation and 512 for the Stage~3 comparison from the development partition. The repeat-assessment partitions contained 11,786 training, 775 tuning, and 1,612 development participants. The 795 development participants with complete panels formed the longitudinal evaluation cohort (Table~\ref{tab:cohorts}). Evaluation participants were excluded from training and tuning.

We assessed external transfer on MIMIC-IV version 3.1~\citep{johnson2023mimiciv,johnson2024mimiciv31}. For adults aged 18 to 89 years, we selected the earliest eligible admission with a complete eight-analyte panel from one specimen obtained within 24 hours of admission. Fixed hash-based ordering yielded two non-overlapping cohorts of 512 patients each. The prompt contained age, recorded sex, and the visible assays from that specimen. Admission diagnoses were reserved for retrospective subgroup assignment. We converted assays to UK Biobank units and froze both model weights and normalization parameters. Appendix~A gives cohort criteria, analyte definitions, and unit conversions.

\begin{table}[t]
\centering
\small
\setlength{\tabcolsep}{6pt}
\renewcommand{\arraystretch}{1.15}
\caption{Participant cohorts used for model training, checkpoint selection, and evaluation. Counts denote unique participants per row; because Stage~3 and retention cohorts were drawn from existing UK Biobank partitions, counts across rows should not be summed. The two MIMIC-IV external cohorts were non-overlapping.}
\label{tab:cohorts}
\begin{tabularx}{\textwidth}{
@{}>{\raggedright\arraybackslash}Xrrr@{}
}
\toprule
Cohort and task setting
& Training
& Tuning pool
& Evaluation \\
\midrule
UK Biobank: clinical tasks and same-visit completion
& 20,516 & 3,000 & 1,024 \\

UK Biobank: repeat-assessment tasks
& 11,786 & 775 & 795 \\

UK Biobank: Stage~3 biochemical tasks
& 4,096 & 256 & 512 \\

\addlinespace
MIMIC-IV cohort 1: external S-PT evaluation
& -- & -- & 512 \\

MIMIC-IV cohort 2: external Stage~3 evaluation
& -- & -- & 512 \\

\addlinespace
UK Biobank: retention of clinical forecasting
& -- & -- & 256 \\

UK Biobank: retention of biochemical forecasting
& -- & -- & 256 \\
\bottomrule
\end{tabularx}
\end{table}

\subsection{Evaluation protocols and comparators}

In completion tests, we withheld the queried clinical modality at baseline or masked part of a laboratory panel (half of the available analytes in UK Biobank and four of eight in MIMIC-IV). Forecasting tests asked which diagnosis and medication categories appeared within 365 days, including categories absent from the preceding record. For the separate biochemical forecast, we used the observed interval between UK Biobank assessments to predict the full panel at the return visit.

For each evidence-update comparison, we scored identical hidden targets before and after disclosure. In UK Biobank we revealed the first 90 days of recorded clinical evidence and predicted the remaining days 91--365 in both conditions, excluding categories already recorded in days 1--90. At the biochemical repeat visit, we assessed cystatin~C after revealing urea and creatinine, HbA1c after revealing glucose, and AST after revealing ALT. Separately, the eight-scenario comparison of the final model with the fixed Stage~2 reference comprised five same-visit tests: urea to creatinine and ALT to AST in both the UK Biobank Stage~3 cohort and MIMIC-IV cohort~2, and glucose to HbA1c in the UK Biobank Stage~3 cohort only. We also evaluated renal and hepatic updating in MIMIC-IV under the independent-generation protocol.

Unadapted Qwen3-14B received the same inputs and target ordering as the trained model. For 365-day clinical forecasting and day-90 updating, we also fitted one histogram gradient-boosting (HGB) classifier per category to the same 20,516 training participants, using demographic, biochemical, horizon, and recency features. A carry-forward baseline predicted repeat-assessment biochemistry from the preceding measurements. To isolate the contribution of Stage~3, we compared the final model with its fixed scenario-aligned S-PT starting checkpoint.

\subsection{Training overview}

Starting from Qwen3-14B, we trained each stage from the preceding checkpoint. For S-PT, we jointly trained LoRA adapters on clinical and biochemical completion, forecasting, and updating tasks, with adapters in all attention and feed-forward projections. For scenario alignment we selected 256 inputs from 128 training participants. The frozen S-PT teacher generated eight independent panels per input. The student learned their joint output format from the resulting matrices, using teacher predictions as targets throughout alignment.

For GRPO, we used 4,096 UK Biobank training participants with complete 16-analyte panels. Training combined completion of eight masked analytes with conditional prediction of a single analyte (creatinine, AST, or HbA1c). Each candidate response provided $M=8$ joint scenarios. On the frozen UK Biobank training-reference scale, we computed empirical scores with dispersion denominator $2M^2$ and assigned weights $\lambda=0.7$ to mean CRPS and $1-\lambda=0.3$ to dimension-normalized ES. Appendix~B lists optimization schedules, task sampling weights, HGB hyperparameters, and prompt schemas.

\subsection{Predictive sampling, metrics, and statistical analysis}

We matched the sampling procedure and scoring rule for each comparison (Appendix~B). In the primary S-PT comparisons with unadapted Qwen3-14B, eight ancestral samples were used for clinical records, and 16 independent panels were scored with fair ensemble denominator $2M(M-1)$ for biochemical tasks~\citep{ferro2014}. In the native Stage~3 comparisons, both the scenario-aligned S-PT reference and the final model generated two responses per input. The $M=8$ scenarios within each response formed one empirical distribution, scored with denominator $2M^2$. We then averaged the two response scores.

For categorical clinical outcomes we reported macro AUROC, macro average precision, Brier score, and logarithmic loss. For biochemical outcomes we reported CRPS, dimension-normalized ES, and the width and empirical coverage of 5th--95th percentile intervals on the log-transformed, training-normalized scale. We calculated loss differences and evidence-update effects within participants. Two-sided 95\% confidence intervals used a nonparametric bootstrap that resampled participants with all their task variants. The UK Biobank S-PT comparisons used 1,000 resamples. Comparisons in MIMIC-IV and those between the final model and the fixed reference used 2,000.

\section{Results}
\label{sec:results}

\subsection{Forecasting the next assessment}

For 795 UK Biobank participants with all 16 analytes measured at a subsequent visit, we asked whether a model could forecast the next panel more accurately than carrying each participant's baseline values forward. The model received baseline biochemistry, demographic features, and the elapsed time to reassessment. With 16 independent draws per participant, the Stage~1 State Pretraining (S-PT) checkpoint achieved a mean continuous ranked probability score (CRPS) of 0.4688, compared with 0.7441 for carry-forward and 0.7103 for unadapted Qwen3-14B. The corresponding energy scores for the joint panel were 0.5905, 0.9416, and 0.8908, respectively (Table~\ref{tab:sft_biochemical}a). Lower scores indicate better agreement with the later measurements. Both comparisons favored the learned forecast at the observed reassessment interval.

\begin{table}[t]
\centering
\small
\setlength{\tabcolsep}{4pt}
\renewcommand{\arraystretch}{1.15}
\caption{Biochemical prediction and evidence updating with the S-PT checkpoint under 16-sample independent generation and fair ensemble scoring. Panel~(a) reports mean CRPS and dimension-normalized energy score across same-visit completion, repeat-assessment generation, and external MIMIC-IV cohort~1 completion; bold values denote the lowest score in each task. Panel~(b) reports target-specific CRPS before and after evidence disclosure for the S-PT checkpoint, where $\Delta = \mathrm{After} - \mathrm{Before}$ (computed before rounding) and negative values indicate improvement.}
\label{tab:sft_biochemical}

\vspace{4pt}
\parbox{\textwidth}{\textbf{(a) Panel completion and repeat-assessment biochemical generation}}
\vspace{3pt}

\begin{tabularx}{\textwidth}{
  @{}>{\raggedright\arraybackslash}X
  l
  >{\centering\arraybackslash}p{1.2cm}
  >{\centering\arraybackslash}p{1.7cm}
  >{\centering\arraybackslash}p{2.1cm}@{}
}
\toprule
Task
& Model
& $n$
& CRPS $\downarrow$
& Energy score $\downarrow$ \\
\midrule
UKB same-visit completion
& Unadapted Qwen3-14B & 1,024 & 1.1701 & 1.3651 \\
& S-PT & 1,024 & \textbf{0.5807} & \textbf{0.7311} \\

\addlinespace
UKB repeat-assessment generation
& Carry-forward & 795 & 0.7441 & 0.9416 \\
& Unadapted Qwen3-14B & 795 & 0.7103 & 0.8908 \\
& S-PT & 795 & \textbf{0.4688} & \textbf{0.5905} \\

\addlinespace
MIMIC-IV cohort 1 completion
& Unadapted Qwen3-14B & 512 & 2.0196 & 2.3794 \\
& S-PT & 512 & \textbf{1.7142} & \textbf{2.0672} \\
\bottomrule
\end{tabularx}

\vspace{10pt}
\parbox{\textwidth}{\textbf{(b) Biochemical evidence updating with the S-PT checkpoint (target-specific CRPS $\downarrow$)}}
\vspace{3pt}

\begin{tabularx}{\textwidth}{
  @{}>{\raggedright\arraybackslash}X
  >{\centering\arraybackslash}p{1.4cm}
  >{\centering\arraybackslash}p{1.4cm}
  >{\centering\arraybackslash}p{1.6cm}
  >{\centering\arraybackslash}p{3.2cm}@{}
}
\toprule
Evidence $\rightarrow$ target
& Before
& After
& $\Delta$
& 95\% CI for $\Delta$ \\
\midrule
\multicolumn{5}{@{}l}{\textit{UKB repeat-assessment updating ($n=795$)}} \\
\addlinespace[3pt]
Urea and creatinine $\rightarrow$ cystatin C
& 0.5237 & 0.4841 & $-0.0396$ & $[-0.0574,-0.0222]$ \\

Glucose $\rightarrow$ HbA1c
& 0.4704 & 0.4558 & $-0.0146$ & $[-0.0309,0.0019]$ \\

ALT $\rightarrow$ AST
& 0.4373 & 0.3053 & $-0.1321$ & $[-0.1609,-0.1052]$ \\

\addlinespace
\multicolumn{5}{@{}l}{\textit{MIMIC-IV cohort 1 updating ($n=512$)}} \\
\addlinespace[3pt]
Urea $\rightarrow$ creatinine
& 1.9639 & 1.3570 & $-0.6069$ & $[-0.7697,-0.4468]$ \\

ALT $\rightarrow$ AST
& 2.2156 & 1.1890 & $-1.0266$ & $[-1.2360,-0.8333]$ \\
\bottomrule
\end{tabularx}
\end{table}

\subsection{Forecasting one year of clinical records and updating at day 90}

We next asked which diagnoses and medications would be recorded over the ensuing 365 days. For 1,024 held-out UK Biobank participants, the baseline histories included earlier diagnoses and medication records. Compared with unadapted Qwen3-14B, S-PT improved discrimination for future diagnoses and medications, including categories absent from the available history. The latter targets capture newly recorded categories within the observation window. For future diagnosis records, macro average precision rose from 0.0493 to 0.1313, and for future medication records it rose from 0.2206 to 0.5677. Baseline modality completion showed similar gains, with macro AUROC rising from 0.6542 to 0.7784 for diagnoses and from 0.6691 to 0.8042 for medications (Table~\ref{tab:sft_clinical}a). Across all eligible categories, macro AUROC was 0.8315 for S-PT and 0.8156 for matched histogram gradient boosting (HGB). S-PT also had higher macro average precision (0.3512 versus 0.3304) and lower log loss (0.07128 versus 0.07292) and Brier score (0.01631 versus 0.01646, Table~\ref{tab:sft_clinical}b).

To isolate the contribution of newly accrued records, we compared two forecasts for the same participants and the same days~91--365, first using the baseline history and then adding the first 90 days of follow-up. We excluded from scoring any category already recorded during those 90 days. For S-PT, log loss decreased after disclosure (paired change $-0.402\times10^{-3}$, 95\% CI $[-0.635,-0.170]\times10^{-3}$). The change in Brier score was smaller and its confidence interval included zero. HGB and unadapted Qwen3-14B also had intervals spanning zero for their changes in log loss (Appendix Table~\ref{tab:clinical_updating}).

\subsection{Using partial laboratory observations to infer the remaining measurements}
\label{sec:res_biochem_sft}

A laboratory result can also narrow the set of plausible values for other measurements taken at the same visit. Under the independent-generation protocol, masking half the UK Biobank baseline panel gave mean CRPS of 0.5807 with S-PT and 1.1701 with unadapted Qwen3-14B. The corresponding joint energy scores were 0.7311 and 1.3651. In MIMIC-IV cohort~1, we withheld four of eight analytes from a single admission specimen in each of 512 US inpatients. With model weights and normalization parameters frozen, mean CRPS was 1.7142 for S-PT and 2.0196 for unadapted Qwen3-14B, and energy score was 2.0672 versus 2.3794 (Table~\ref{tab:sft_biochemical}a).

We then revealed selected measurements and rescored the same target before and after disclosure (Table~\ref{tab:sft_biochemical}b). At the UK repeat assessment, revealing ALT reduced AST CRPS by 0.1321, and revealing urea and creatinine reduced cystatin~C CRPS by 0.0396. Both paired confidence intervals excluded zero. The smaller change in HbA1c prediction after glucose disclosure had a confidence interval spanning zero. In MIMIC-IV cohort~1, revealing urea reduced creatinine CRPS (after minus before, $-0.6069$, 95\% CI $[-0.7697,-0.4468]$), and revealing ALT reduced AST CRPS ($-1.0266$, $[-1.2360,-0.8333]$).

\begin{table}[t]
\centering
\small
\setlength{\tabcolsep}{4pt}
\renewcommand{\arraystretch}{1.14}
\caption{Clinical prediction performance on the 1,024 UK Biobank development participants before and after Stage~1 State Pretraining (S-PT). Panel~(a) compares unadapted Qwen3-14B and S-PT on baseline state completion and 365-day category-specific forecasting, including previously unrecorded categories. Panel~(b) compares overall 365-day clinical prediction (macro-averaged across all eligible diagnosis and medication categories combined) against histogram gradient boosting (HGB). Bold values denote the best point estimate in each comparison.}
\label{tab:sft_clinical}

\vspace{4pt}
\parbox{\textwidth}{\textbf{(a) Clinical state completion and category-specific forecasting}}\\[2pt]
\begin{tabularx}{\textwidth}{
  @{}>{\raggedright\arraybackslash}X
  >{\centering\arraybackslash}p{1.65cm}
  >{\centering\arraybackslash}p{1.65cm}
  p{0.25cm}
  >{\centering\arraybackslash}p{1.65cm}
  >{\centering\arraybackslash}p{1.65cm}@{}
}
\toprule
& \multicolumn{2}{c}{Macro AUROC $\uparrow$}
&
& \multicolumn{2}{c}{Macro AP $\uparrow$} \\
\cmidrule{2-3}
\cmidrule{5-6}
Task
& Unadapted
& S-PT
&
& Unadapted
& S-PT \\
\midrule
Diagnosis completion
& 0.6542 & \textbf{0.7784} & & 0.1250 & \textbf{0.2234} \\
Medication completion
& 0.6691 & \textbf{0.8042} & & 0.2165 & \textbf{0.4224} \\

\addlinespace
Future diagnosis records
& 0.7051 & \textbf{0.7838} & & 0.0493 & \textbf{0.1313} \\
Future medication records
& 0.7720 & \textbf{0.8783} & & 0.2206 & \textbf{0.5677} \\

\addlinespace
Previously unrecorded diagnoses
& 0.6467 & \textbf{0.7274} & & 0.0302 & \textbf{0.0636} \\
Previously unrecorded medications
& 0.6843 & \textbf{0.7309} & & 0.0464 & \textbf{0.0628} \\
\bottomrule
\end{tabularx}

\vspace{10pt}
\parbox{\textwidth}{\textbf{(b) Overall 365-day clinical prediction}}\\[2pt]
\begin{tabular*}{\textwidth}{@{\extracolsep{\fill}}lcccc@{}}
\toprule
Model
& Macro AUROC $\uparrow$
& Macro AP $\uparrow$
& Log loss $\downarrow$
& Brier $\downarrow$ \\
\midrule
Unadapted Qwen3-14B
& 0.7388 & 0.1356 & 0.33483 & 0.03683 \\
Histogram gradient boosting (HGB)
& 0.8156 & 0.3304 & 0.07292 & 0.01646 \\
S-PT
& \textbf{0.8315} & \textbf{0.3512} & \textbf{0.07128} & \textbf{0.01631} \\
\bottomrule
\end{tabular*}
\end{table}

\subsection{Additional gains from outcome-based training on same-visit laboratory predictions}
\label{sec:res_grpo}

\begin{figure}[t]
  \centering
  \includegraphics[width=\textwidth]{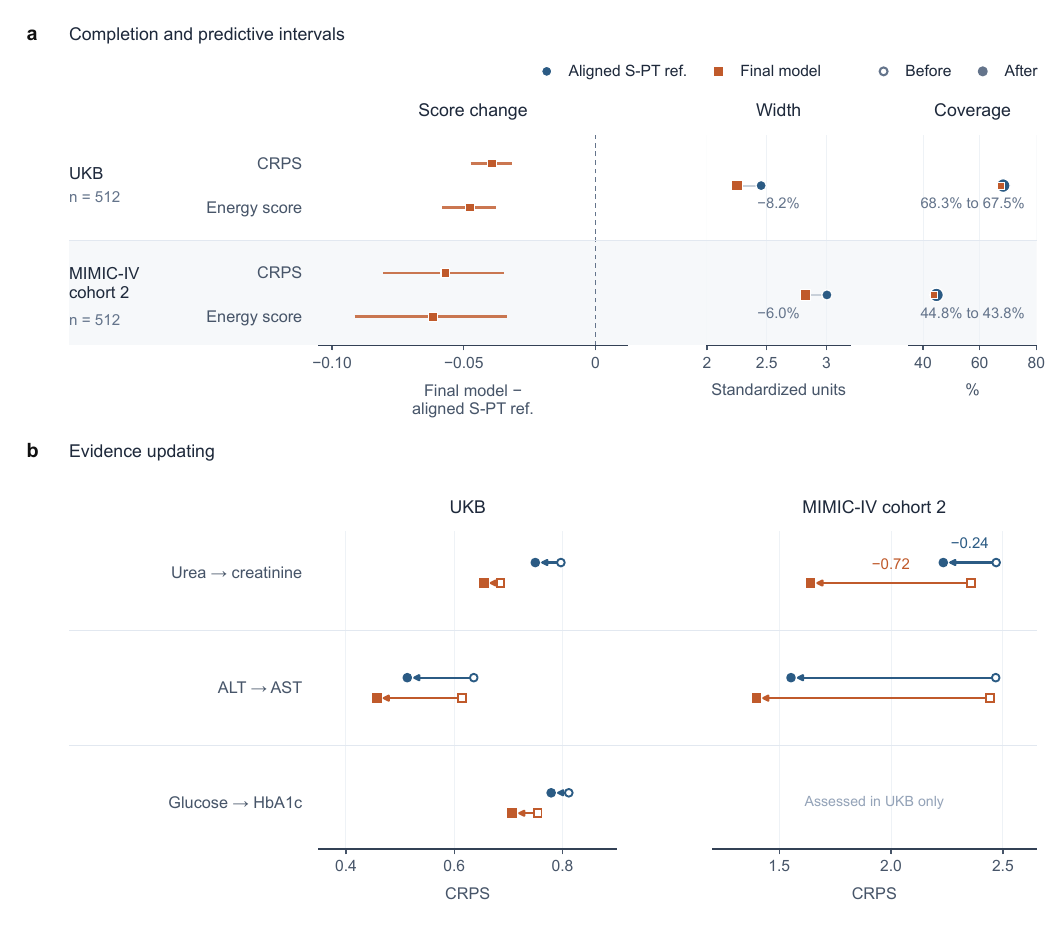}
  \caption{\textbf{Final model versus the fixed scenario-aligned S-PT reference using joint multi-scenario predictions ($M=8$; $n=512$ per cohort).} \textbf{a}, Biochemical panel completion on UK Biobank (UKB) and external MIMIC-IV cohort 2. Shown are paired score differences ($\text{final model} - \text{aligned S-PT ref.}$, where negative values indicate improvement, with 95\% participant-level bootstrap CIs from 2,000 resamples; left), alongside standardized 5th--95th interval width (middle) and empirical coverage (right) for the scenario-aligned S-PT reference (blue circles) and the final model (orange squares). \textbf{b}, Coupled biochemical evidence updating showing target CRPS before (open) and after (filled) disclosure. Arrows denote within-model updates, and glucose-to-HbA1c was assessed in UKB only.}
  \label{fig:grpo_performance}
\end{figure}

We compared the final model with its fixed Stage~2 scenario-aligned S-PT reference using the same eight-scenario output format. On 512 held-out UK Biobank participants, the final model improved both the per-analyte CRPS ($\Delta=-0.0393$, 95\% CI $[-0.0474,-0.0317]$) and the joint energy score ($\Delta=-0.0476$, $[-0.0582,-0.0377]$), where $\Delta$ is final minus reference. We repeated the comparison without refitting in a separate set of 512 US inpatients, MIMIC-IV cohort~2. The corresponding differences were $-0.0570$ ($[-0.0805,-0.0348]$) for CRPS and $-0.0617$ ($[-0.0914,-0.0336]$) for energy score (Fig.~\ref{fig:grpo_performance}a, Appendix Table~\ref{tab:grpo_performance}a).

We also compared how the two checkpoints used a newly revealed result. The final model had lower target CRPS after disclosure on all five comparisons (three UK and two US), and a larger reduction from its own pre-disclosure score on four of five (Fig.~\ref{fig:grpo_performance}b, Appendix Table~\ref{tab:grpo_performance}b). In US inpatients, disclosing urea reduced creatinine CRPS by 0.7193 with the final model and by 0.2365 with the reference. Disclosing ALT reduced AST CRPS by 1.0448 and 0.9156, respectively. The exception to the larger within-model reduction occurred in the UK urea-to-creatinine task. The final model started at 0.6855 and ended at 0.6547, already below the reference model's post-disclosure score of 0.7499.

\begin{figure}[t]
  \centering
  \includegraphics[width=\textwidth]{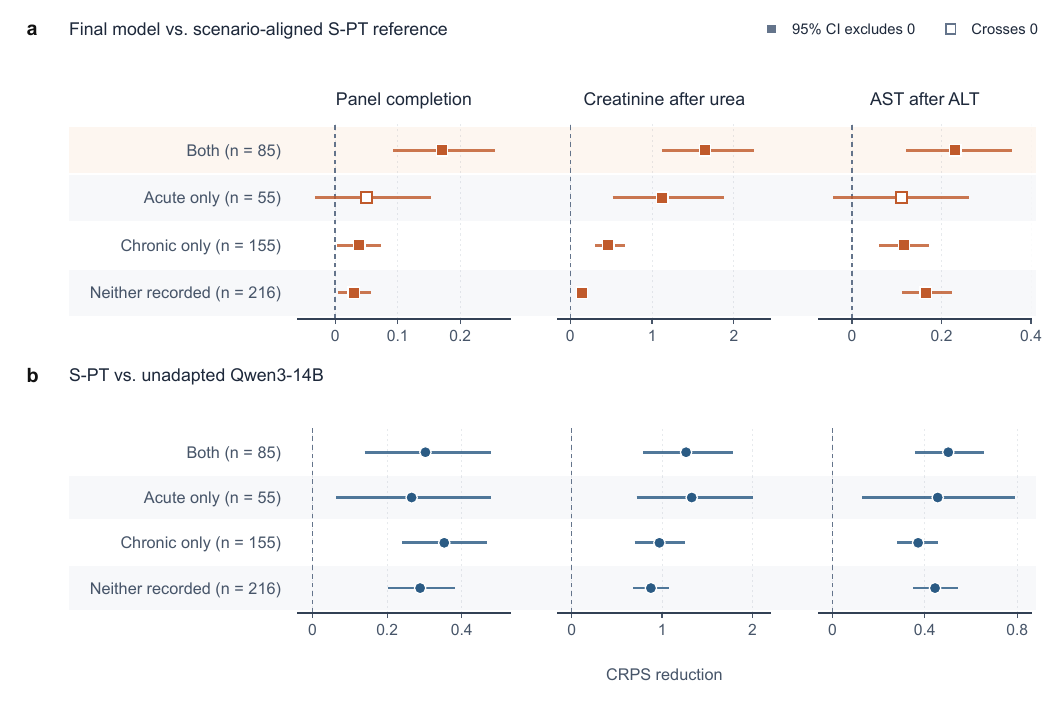}
  \caption{\textbf{Patient-paired training-stage gains across clinical subgroups in MIMIC-IV cohort 2 ($n=511$ of 512 admissions with matched ICD records).} Admissions are stratified by selected ICD-coded chronic conditions (diabetes, chronic kidney disease, or chronic pulmonary disease) and acute conditions (acute kidney injury, pneumonia, or sepsis). Columns evaluate panel completion (left), creatinine after urea (middle), and AST after ALT (right). \textbf{a}, Final model versus the scenario-aligned S-PT reference using joint multi-scenario predictions ($M=8$, empirical CRPS; orange squares, with filled squares indicating 95\% CIs excluding zero and open squares crossing zero). \textbf{b}, S-PT versus unadapted Qwen3-14B using independent sampling ($M=16$, fair CRPS; blue circles). Error bars denote 95\% paired bootstrap confidence intervals, positive values indicate improvement, and horizontal scales differ across panels.}
  \label{fig:subgroup_stage_gains}
\end{figure}

To examine how these inpatient gains distributed across clinical presentations, we grouped 511 of the 512 admissions in MIMIC-IV cohort~2 using selected diagnoses. These comprised chronic only ($n=155$), acute only ($n=55$), both ($n=85$), or neither recorded ($n=216$). For creatinine after urea disclosure, the final model's improvement over the Stage~2 reference had a paired 95\% confidence interval excluding zero in all four groups. For panel completion and AST after ALT disclosure, the interval excluded zero in three groups and spanned zero in the acute-only group (Fig.~\ref{fig:subgroup_stage_gains}a). Comparing the magnitude of the within-patient update gave a similar pattern for kidney and liver measurements (Appendix Fig.~\ref{fig:evidence_update_subgroups}). Under the separate independent-generation protocol, S-PT improved on unadapted Qwen3-14B in all 12 subgroup--task comparisons (Fig.~\ref{fig:subgroup_stage_gains}b).

\subsection{External interval coverage and performance beyond the optimization tasks}
\label{sec:res_subgroups_retention}


\begin{figure*}[t]
\centering
\includegraphics[width=\textwidth]{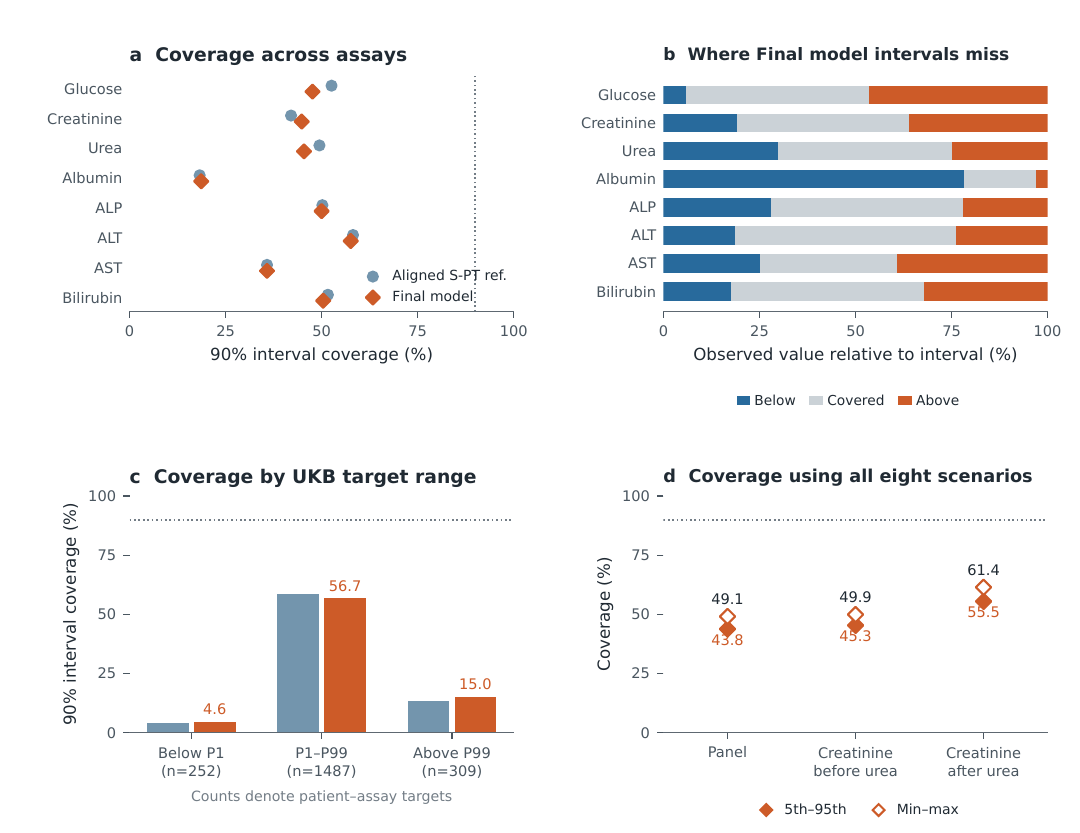}
\caption{\textbf{External interval coverage diagnostics in MIMIC-IV cohort~2.} \textbf{a}, Empirical 90\% interval coverage by assay for the scenario-aligned S-PT reference and the final model. \textbf{b}, Share of observed inpatient values falling below, within, or above the final model's intervals. \textbf{c}, Coverage stratified by UK Biobank reference quantiles, pooled across all 2,048 patient--assay targets. \textbf{d}, Comparison of 5th--95th percentile and eight-scenario min--max coverage for panel completion (macro-averaged across the eight assays) and for creatinine before and after urea disclosure.}
\label{fig:coverage_diagnostics}
\end{figure*}

Interval coverage provided a separate test of the reliability of the generated distributions. From the reference to the final model, 5th--95th percentile intervals narrowed by 8.2\% in the UK cohort and 6.0\% in the US cohort. Empirical coverage declined from 68.28\% to 67.48\% in the UK and from 44.75\% to 43.78\% in the US (Fig.~\ref{fig:grpo_performance}a). Among 2,048 masked US patient--assay values, the final model's coverage was 56.7\% for measurements within the UK training distribution's 1st--99th percentile range ($n=1{,}487$), 4.6\% below it ($n=252$), and 15.0\% above it ($n=309$). Albumin showed the largest coverage shortfall. Using the full range of the eight scenarios increased assay-averaged panel coverage from 43.8\% to 49.1\%. For creatinine, disclosing urea raised coverage from 45.3\% to 55.5\%, or to 61.4\% with the full scenario range (Fig.~\ref{fig:coverage_diagnostics}). Individual examples illustrate the distinction between a shift toward the measured value and an interval that contains it (Appendix Fig.~\ref{fig:renal_cases}).

Finally, we returned to the follow-up tasks that were excluded from the GRPO objective. On the held-out UK subsets ($n=256$ per task), one-year discrimination changed little from the Stage~2 reference to the final model (macro AUROC 0.82657 to 0.82653, macro average precision 0.37577 to 0.37657). Log loss rose from 0.07082 to 0.07659 and Brier score from 0.01547 to 0.01702. For future biochemical panels, CRPS likewise rose from 0.5083 to 0.5130 (Appendix Table~\ref{tab:grpo_retention}). Across all 795 participants with repeat measurements, the final model's fair energy score was slightly worse than that of the Stage~2 reference. The paired difference (reference minus final) was $-0.0047$ (95\% CI $[-0.0083,-0.0011]$). The initial gain from S-PT over unadapted Qwen3-14B had been $+0.3004$ ($[+0.2851,+0.3159]$), and both later checkpoints retained the broad distribution of observed panels on the shared projection (Appendix Fig.~\ref{fig:retention_geometry}). The improvement from final-stage training therefore applied most clearly to the same-visit tasks on which it was optimized.

\section{Discussion and outlook}

A forecast made at treatment initiation needs to carry information from the patient's past into a future visit. The repeat-assessment experiment isolates one part of that problem. Knowing baseline physiology and the interval to reassessment gave S-PT a substantial advantage over carrying the last measurement forward. The clinical forecasting experiment isolates another part: dated histories, including prescriptions, supported forecasts of later records. These were separate evaluation tasks. The first estimates a future laboratory panel without an assigned regimen input. The second uses prescribing history but leaves the contribution of drug identity unmeasured. Together they define a baseline for testing whether the assigned drug regimen adds information about the endpoint at scheduled trial visits.

The training stages contributed differently to these tasks. The largest gain in longitudinal laboratory forecasting came from S-PT. Subsequent optimization used same-visit laboratory outcomes and improved the final model's scores on that task, including in an external hospital cohort. The final model also made better use of a newly disclosed urea value when estimating creatinine in that cohort. Its one-year clinical discrimination remained close to the scenario-aligned reference, while its probability losses increased and its repeat-panel score worsened slightly. A training objective for several post-treatment visits would therefore need evaluation against measurements at those visits.

The external intervals show why a trajectory model also needs calibration in its intended population. A nominal 90\% interval from the final model covered 43.78\% of the measured inpatient values. Coverage was especially low beyond the UK Biobank reference range. Eight generated scenarios give limited resolution in the tails, and both the population and the measurement process differed between cohorts. An application that depends on extreme laboratory results would need calibration and evaluation at those extremes in its own patients. Laboratory ordering, visit timing, and the availability of full repeat panels also influence which outcomes an observational evaluation can score.

\subsection{Testing forecasts under trial-assigned drug regimens}
\label{outlook}

The dashed branch in Fig.~\ref{fig:method} proposes Causality-Guided Supervised Fine-Tuning (C-SFT). It would use controlled comparisons to train a model that receives the pretreatment history, the assigned investigational or comparator regimen, and the scheduled visits, and predicts the endpoint trajectory across those visits. A direct test could use a completed randomized trial held out from fitting and model selection. Before examining its follow-up, one would fix an endpoint, at least two scheduled assessments, the handling of missing measurements and treatment discontinuation, and the scale on which change from baseline is compared. The initial forecast would use only information available at assignment.

Two comparisons would answer different questions. First, use the same fitted model to forecast each participant's endpoint trajectory twice at randomization, once with the assigned regimen supplied and once with the entire regimen field withheld. Keep the pretreatment history and visit schedule fixed. Compare paired forecast scores at the prespecified visits, and check whether predicted ranges cover the observed outcomes in each arm. This measures the additional predictive value of knowing the assignment. Second, predict trajectories for the same baseline population under the investigational regimen and under its comparator. At each prespecified visit, compare the predicted difference in mean endpoint values between arms with the randomized trial estimate and its uncertainty. A trial can benchmark this group contrast even though it observes only one treatment course for each participant. An observational new-user comparison would additionally require explicit eligibility and treatment strategies, aligned time zero, and adjustment for confounding~\citep{hernan2025targettrial}.

The present experiments use a single 14B backbone. The common tasks and scores offer a way to compare future runs across training populations and model sizes. If independent trials support both tests, a future use would be to rehearse a proposed trial before recruitment. For a population meeting the proposed eligibility criteria, investigators could then compare candidate visit schedules against the predicted endpoint trajectories and their uncertainty under each regimen.

\clearpage
\bibliographystyle{isoplex-report}
\bibliography{references}
\clearpage
\appendix
\section{Cohort Construction, Preprocessing, and Clinical Subgroup Definitions}
\label{app:cohort_preprocessing}

\subsection{Cohort filtering and split alignment}
\label{app:cohort_filtering}

UK Biobank partitions were defined at the participant level using a fixed hash-based assignment. The clinical dataset comprised 20,516 training, 3,000 tuning, and 5,000 development participants with linked England TPP primary-care records. Eligibility required valid age and recorded sex, at least eight positive baseline biochemical measurements with reportability flag~1, a valid baseline assessment date, and a 365-day follow-up window ending by May 31, 2016. Participants had to be alive at baseline, with one documented TPP registration covering the year before baseline through day~365 or death, whichever occurred first. Participants lost to follow-up before that endpoint were excluded.

The same-visit and clinical S-PT evaluation used 1,024 participants selected from the 5,000-person development partition. The Stage~3 evaluation used 512 development participants with all 16 baseline analytes observed and age 18--89 years. These two evaluation subsets shared 105 participants; neither overlapped the clinical training or tuning partitions. The longitudinal dataset contained 11,786 training, 775 tuning, and 1,612 development participants. Evaluation of the complete 16-analyte repeat-assessment panel used the 795 development participants with complete baseline and repeat measurements. Participants with a recorded repeat-assessment date were excluded when constructing the clinical development partition, separating it from the repeat-assessment evaluation cohort. These evaluations reused established development partitions, and the separately reserved test partition was not used; all model training, hyperparameter choices, and checkpoint selections relied exclusively on the training and tuning partitions, keeping all development partitions strictly held out from model selection.

Clinical histories covered the 3,652 days before baseline. Primary-care diagnoses were dated by code entry, prescriptions by issue date, and hospital diagnoses by the later of the episode-end and discharge dates. Baseline self-reports were assigned to day~0. Records after death were excluded. For each prediction origin, input histories were restricted to records available on or before that origin. The same prescription category could enter the forecast in two distinct roles. An issued prescription was available as history once recorded. An issue during days 1--365 could count toward a future medication-category target. The issue date establishes when a prescription was recorded and does not establish when or whether the patient took it. Clinical forecasting targeted records on days 1--365. Day-90 updating used the same days 91--365 outcome window before and after revealing the first 90 days of evidence. Categories already recorded during those first 90 days were excluded from updating scores for that participant, while the requested category list remained unchanged. For completion tasks, the hidden laboratory values or all records of the hidden clinical modality were removed before constructing the prompt.

MIMIC-IV version~3.1 provided two external cohorts of 512 distinct patients each. We selected the earliest eligible admission for each patient, requiring recorded sex F or M, age 18--89 years, an anchor age below 90, and discharge after admission. A seed-42 deterministic ordering was used to screen up to 65,536 eligible patients. Eligible specimens contained all eight mapped blood chemistry analytes: glucose, creatinine, urea nitrogen, albumin, alkaline phosphatase, ALT, AST, and total bilirubin. Specimens had to be collected within 24 hours after admission, with results stored no earlier than collection and no later than discharge. All eight analytes were required to share a positive specimen identifier and a single collection timestamp. Duplicate records were accepted only when they agreed on the numerical value. Measurements with nonfinite or non-positive values, values above $10^{12}$, unrecognized units, or disagreement between the textual and numerical result fields were excluded. The earliest qualifying specimen was retained for each patient, followed by deterministic selection of 512 patients.

The first cohort supported frozen-weight transfer evaluation of unadapted Qwen3-14B and the S-PT checkpoint under the 16-sample independent-generation protocol. The second cohort was constructed with all first-cohort patients excluded before selection and supported native eight-scenario evaluation of the scenario-aligned S-PT reference and the final model; to compare both training stages within the same external patient population, MIMIC-IV cohort~2 was additionally evaluated under the 16-sample independent-generation protocol for the clinical subgroup analyses (Fig.~\ref{fig:subgroup_stage_gains}). Accordingly, cohort membership identifies the patient population, whereas the sampling and scoring protocol is specified separately for each comparison. MIMIC-IV prompts contained age, recorded sex, and the visible measurements from the selected specimen. Admission diagnosis codes were used only for retrospective subgroup assignment, never as model inputs. For panel completion, four of the eight analytes were masked. In renal updating, creatinine remained hidden while urea was revealed; in liver updating, AST remained hidden while ALT was revealed.

\subsection{Variable encoding and biochemical standardization}
\label{app:variable_encoding}

\begin{table}[htbp]
\centering
\small
\setlength{\tabcolsep}{4pt}
\renewcommand{\arraystretch}{1.12}
\caption{Biochemical analytes, physical units, and frozen UK Biobank training-set normalization parameters. The additional scale $\tau_k$ normalizes baseline--repeat changes for scoring.}
\label{tab:analyte_params}
\begin{tabular*}{\textwidth}{@{\extracolsep{\fill}}lllrrr@{}}
\toprule
Analyte & Abbreviation & Unit & $\mu_k$ & $\sigma_k$ & $\tau_k$ \\
\midrule
Total cholesterol          & TC         & mmol/L       &  1.716804 & 0.208683 & 0.839827 \\
HDL cholesterol            & HDL        & mmol/L       &  0.336732 & 0.261675 & 0.542853 \\
LDL direct                 & LDL        & mmol/L       &  1.236137 & 0.256070 & 0.849654 \\
Triglycerides              & TG         & mmol/L       &  0.418599 & 0.517836 & 0.812244 \\
Glucose                    & Glucose    & mmol/L       &  1.614007 & 0.177395 & 0.994395 \\
Glycated hemoglobin        & HbA1c      & mmol/mol     &  3.572302 & 0.153838 & 0.594204 \\
Creatinine                 & Creatinine & $\mu$mol/L   &  4.260159 & 0.209077 & 0.591259 \\
Cystatin C                 & Cystatin C & mg/L         & -0.111354 & 0.166863 & 0.551950 \\
Urea                       & Urea       & mmol/L       &  1.658879 & 0.245780 & 0.877472 \\
Albumin                    & Albumin    & g/L          &  3.810262 & 0.057625 & 1.004517 \\
Alkaline phosphatase       & ALP        & U/L          &  4.383057 & 0.276877 & 0.659891 \\
Alanine aminotransferase   & ALT        & U/L          &  3.043671 & 0.451438 & 0.859889 \\
Aspartate aminotransferase & AST        & U/L          &  3.222225 & 0.275022 & 0.876258 \\
Gamma-glutamyltransferase  & GGT        & U/L          &  3.369491 & 0.621889 & 0.594981 \\
Total bilirubin            & Bilirubin  & $\mu$mol/L   &  2.122407 & 0.390586 & 0.748669 \\
C-reactive protein         & CRP        & mg/L         &  0.319993 & 1.056057 & 0.881076 \\
\bottomrule
\end{tabular*}
\end{table}

Recorded diagnoses were normalized to three-character ICD-10 families. TPP CTV3 terms were mapped only when their available mappings resolved unambiguously to one such family. Prescription records were represented by six-digit British National Formulary (BNF) paragraphs; declared BNF codes were checked against available drug-name mappings, and code-name conflicts were excluded. Baseline self-reported conditions and medications retained their UK Biobank coding identifiers in separate source-specific namespaces. The training-derived history vocabulary contained 1,125 clinical concepts plus padding. The prediction vocabulary was a subset of 128 targets: the 64 most frequent eligible diagnosis families and 64 most frequent medication paragraphs, each recorded in at least 100 training participants during follow-up. Diagnosis targets were selected from ICD-10 chapters A--Q. Thus, the 128 prediction targets were distinct from the larger history vocabulary.

Repeated events were consolidated within participant, concept, source, and relative month, retaining the latest record. Histories contained at most 128 events, preserving up to 32 earliest distinct diagnosis records together with recent events, and were then ordered chronologically. Category discrimination was macro-averaged over eligible targets with at least one positive and one negative participant in the evaluated cohort (yielding, for example, 118 rankable targets in the 256-person clinical retention evaluation after Stage~3).

The biochemical panel contained the 16 analytes listed in Table~\ref{tab:analyte_params}. For repeat-assessment forecasting, baseline measurements, demographic features, and the elapsed interval identified the prediction context. The observed target was the panel at that return visit. Intermediate values and a new treatment assignment were outside this interface. Prompts and numerical responses used physical units. UK Biobank preprocessing retained finite, positive measurements with reportability flag~1. MIMIC-IV measurements were converted to the corresponding UK Biobank units using the fixed mappings in Table~\ref{tab:mimic_units}; unmapped assays were not supplied as observations.

For normalization, each positive physical measurement $x_k$ was transformed as
\begin{equation}
  z_k = \frac{\log x_k - \mu_k}{\sigma_k},
  \qquad
  x_k = \exp(\mu_k + \sigma_k z_k).
  \label{eq:log_norm}
\end{equation}
No additive shift was used ($\epsilon_k = 0$ for every assay). The frozen values of $\mu_k$ and $\sigma_k$ were originally estimated from a 16,076-person UK Biobank training subset using the mean and sample standard deviation of log measurements, and were reused unchanged across all subsequent S-PT, Stage~3, and external evaluations.

Biochemical scoring included a further training-derived scale,
\begin{equation}
  \tau_k = \mathrm{SD}_{\mathrm{train}}\!\left(z_{k,\mathrm{repeat}} - z_{k,\mathrm{baseline}}\right),
  \qquad
  y_k = \frac{z_k}{\tau_k}.
  \label{eq:tau_scale}
\end{equation}
Here $\tau_k$ was computed from available baseline--repeat pairs among the 11,786 longitudinal training participants using the population standard deviation and ignoring missing pairs. CRPS, energy scores, and interval widths were computed on the $y_k$ scale. Neither normalization stage was fitted to a held-out UK Biobank cohort or to MIMIC-IV. Parameters in Table~\ref{tab:analyte_params} are rounded to six decimal places; scoring used their stored precision.

\subsection{MIMIC-IV clinical subgroup definitions}
\label{app:mimic_subgroups}

MIMIC-IV cohort~2 was stratified retrospectively using admission ICD diagnosis records (Table~\ref{tab:subgroup_codes}). The chronic flag indicated any recorded diabetes, chronic kidney disease, or chronic pulmonary disease; the acute flag indicated any recorded acute kidney injury, pneumonia, or sepsis. Crossing the two flags yielded chronic only ($n=155$), acute only ($n=55$), both ($n=85$), and neither recorded ($n=216$). One admission lacked matched diagnosis records, leaving 511 classifiable admissions; this admission remained in all overall cohort~2 analyses. The neither-recorded group had no record of these six selected condition families. Diagnosis labels used to assign these groups were never supplied to the models.

\begin{table}[!t]
\centering
\small
\setlength{\tabcolsep}{4pt}
\renewcommand{\arraystretch}{1.12}
\caption{Fixed unit conversions for the eight mapped MIMIC-IV analytes. Multipliers act on the original numerical result; urea nitrogen was converted to urea concentration.}
\label{tab:mimic_units}
\begin{tabular*}{\textwidth}{@{\extracolsep{\fill}}lcllr@{}}
\toprule
Analyte & Item ID & Source unit & Target unit & Multiplier \\
\midrule
Glucose              & 50931 & mg/dL         & mmol/L      & 0.0555 \\
Creatinine           & 50912 & mg/dL         & $\mu$mol/L  & 88.4 \\
Urea nitrogen        & 51006 & mg/dL         & mmol/L urea & 0.357 \\
Albumin              & 50862 & g/dL          & g/L         & 10 \\
Alkaline phosphatase & 50863 & IU/L or U/L   & U/L         & 1 \\
ALT                  & 50861 & IU/L or U/L   & U/L         & 1 \\
AST                  & 50878 & IU/L or U/L   & U/L         & 1 \\
Total bilirubin      & 50885 & mg/dL         & $\mu$mol/L  & 17.1 \\
\bottomrule
\end{tabular*}
\end{table}

\begin{table}[!t]
\centering
\small
\setlength{\tabcolsep}{4pt}
\renewcommand{\arraystretch}{1.15}
\caption{Exact ICD code families used for retrospective subgroup assignment in MIMIC-IV cohort~2. Codes were uppercased with decimal points removed prior to prefix matching; ranges are inclusive.}
\label{tab:subgroup_codes}
\begin{tabularx}{\textwidth}{
  @{}>{\raggedright\arraybackslash}p{4.0cm}
  >{\raggedright\arraybackslash}X
  >{\raggedright\arraybackslash}X@{}
}
\toprule
Condition & ICD-9-CM prefixes & ICD-10-CM prefixes \\
\midrule
\multicolumn{3}{@{}l}{\textbf{Chronic flag}} \\
Diabetes                  & 250 & E10--E14 \\
Chronic kidney disease    & 585 & N18 \\
Chronic pulmonary disease & 490--505; 4168, 4169, 5064, 5081, 5088 & J40--J47; J60--J67; I278, I279, J684, J701, J703 \\
\addlinespace[4pt]
\multicolumn{3}{@{}l}{\textbf{Acute flag}} \\
Acute kidney injury       & 584 & N17 \\
Pneumonia                 & 480--486 & J12--J18 \\
Sepsis / septicemia       & 038, 99591, 99592 & A40, A41 \\
\bottomrule
\end{tabularx}
\end{table}

\section{Serialization Interfaces, Training Details, and Evaluation Metrics}
\label{app:interfaces_training_metrics}

\subsection{Prompt templates and output schemas}
\label{app:prompt_schemas}

Patient information was serialized as ordinary text and processed by the original Qwen3-14B tokenizer. Clinical records specified their concept, description, source, and time relative to the prediction origin. Numerical observations retained their names, values, and physical units. Requested outputs were listed explicitly and generated through the original language-model head. Two output interfaces were used:
\begin{enumerate}
  \item \textbf{Independent-generation interface.} Each response contained one JSON array: a binary array for clinical-category tasks or a numerical vector for biochemical tasks. Clinical evaluation used 8 independent ancestral generations per input; biochemical evaluation used 16. Category probabilities were obtained by averaging the constrained conditional probability of the binary token \texttt{1} across the eight sampled preceding-output sequences, rather than by counting generated ones.
  \item \textbf{Eight-scenario joint-output interface.} Each response contained an $8\times D$ numerical matrix. Columns identified the requested analytes in their specified order. Each row gave one possible realization of all $D$ hidden values for the same patient at the same visit. The row index distinguished alternative realizations at that visit. Native evaluation sampled two responses per input, scored each eight-scenario distribution separately, and then averaged the two response-level scores (the two responses were not concatenated into a 16-member ensemble).
\end{enumerate}

The following compact examples use entirely synthetic values to illustrate both schemas (they are not patient records or evaluated model outputs). Both request creatinine after urea has been observed.

\vspace{4pt}
\noindent\textbf{Independent-generation interface (synthetic example).}\\[2pt]
\noindent\fbox{\begin{minipage}{\dimexpr\textwidth-2\fboxsep-2\fboxrule\relax}
\footnotesize\ttfamily\raggedright
Generate the requested laboratory measurements from the observed patient information.\\
Age at baseline: 60.0 years. Recorded sex: female.\\
Observed measurements at this visit:\\
Glucose: 5.6 mmol/L.\\
Urea: 7 mmol/L.\\
Albumin: 43 g/L.\\
Alkaline phosphatase: 80 U/L.\\
Alanine aminotransferase: 24 U/L.\\
Aspartate aminotransferase: 23 U/L.\\
Total bilirubin: 10 umol/L.\\
Complete the remaining measurements from the same visit.\\
Requested measurements in exact output order:\\
Creatinine; unit: umol/L.\\
Return ONLY one JSON array of numbers in these original units and in the requested order. No explanation.\\[4pt]
Example response:\\
{[85]}
\end{minipage}}

\vspace{6pt}
\noindent\textbf{Eight-scenario joint-output interface (synthetic example).}\\[2pt]
\noindent\fbox{\begin{minipage}{\dimexpr\textwidth-2\fboxsep-2\fboxrule\relax}
\footnotesize\ttfamily\raggedright
Predict a probability distribution for the requested patient laboratory state.\\
Age: 60.0 years. Recorded sex: female.\\
Observed measurements from this visit:\\
Glucose: 5.6 mmol/L.\\
Urea: 7 mmol/L.\\
Albumin: 43 g/L.\\
Alkaline phosphatase: 80 U/L.\\
Alanine aminotransferase: 24 U/L.\\
Aspartate aminotransferase: 23 U/L.\\
Total bilirubin: 10 umol/L.\\
Complete the following hidden measurements from the SAME visit, in this exact order:\\
Creatinine; unit: umol/L.\\
Represent uncertainty with exactly 8 plausible joint scenarios.\\
Each scenario must contain every requested measurement in the stated order.\\
Use clinically plausible variation across scenarios rather than repeating one point estimate.\\
Final answer: ONLY one JSON matrix with 8 rows and 1 numeric columns.\\
Use positive finite numbers in the original units, at most five significant digits.\\
No text outside the final matrix.\\
If reasoning is enabled, keep the reasoning brief and put the matrix after it.\\[4pt]
Example response:\\
{[[74], [81], [86], [90], [95], [105], [119], [142]]}
\end{minipage}}
\vspace{6pt}

Independent generation used grammar-constrained decoding with a fixed array length. Native eight-scenario generation was unconstrained and evaluated by a deterministic parser. The parser accepted the required matrix, eight scalars for a single target, or eight explicit numerical rows with only the outer wrapper or row separators missing. It could remove a surrounding code fence but did not alter numerical values, repeat a single vector, or select a response using the target. A valid biochemical output had the requested dimensions and finite values in $(0, 10^{12}]$. In the original UK Biobank S-PT evaluation, syntactic parsing succeeded for all 16,384 same-visit outputs per model and all 12,720 outputs per model in each repeat-assessment scenario. Numerical validity was assessed separately; panel-completion acceptance counts are reported in Table~\ref{tab:output_acceptance}.

An invalid independent draw was replaced by a joint empirical draw from eligible UK Biobank training participants; an invalid native response was replaced by eight such joint draws. Fallback random draws were shared across compared models and did not use evaluation outcomes. The training pool matched the task: baseline measurements for same-visit completion and repeat measurements for longitudinal generation. Stage~3 evaluation used the selected 4,096-person training pool. Failed responses remained in the scoring denominator. For binary clinical outputs, a malformed array or missing binary-token probability triggered an evaluation error rather than numerical imputation.

\begin{table}[!t]
\centering
\small
\setlength{\tabcolsep}{4pt}
\renewcommand{\arraystretch}{1.12}
\caption{Output acceptance in biochemical panel completion. Counts refer to individual responses, not patients, and require the exact target shape with valid positive numerical values. The native interface records combined schema and numerical acceptance; its eight within-response scenarios are not separate response counts. Scenario-aligned S-PT ref.\ denotes the scenario-aligned S-PT reference.}
\label{tab:output_acceptance}
\begin{tabular*}{\textwidth}{@{\extracolsep{\fill}}llrrr@{}}
\toprule
Evaluation setting & Model & Accepted / total & Accepted (\%) & Fallbacks \\
\midrule
UKB, 16 draws                & Unadapted Qwen3-14B & 16,348 / 16,384 &  99.7803 & 36 \\
MIMIC-IV cohort 1, 16 draws  & Unadapted Qwen3-14B &  8,189 /  8,192 &  99.9634 &  3 \\
UKB, 16 draws                & S-PT                & 16,381 / 16,384 &  99.9817 &  3 \\
MIMIC-IV cohort 1, 16 draws  & S-PT                &  8,190 /  8,192 &  99.9756 &  2 \\
\addlinespace[3pt]
UKB, 8 scenarios             & Scenario-aligned S-PT ref.     &  1,022 /  1,024 &  99.8047 &  2 \\
UKB, 8 scenarios             & Final model                 &  1,024 /  1,024 & 100.0000 &  0 \\
MIMIC-IV cohort 2, 8 scenarios & Scenario-aligned S-PT ref.   &  1,021 /  1,024 &  99.7070 &  3 \\
MIMIC-IV cohort 2, 8 scenarios & Final model               &  1,023 /  1,024 &  99.9023 &  1 \\
\bottomrule
\end{tabular*}
\end{table}

\subsection{Training objectives for the three stages and HGB comparator hyperparameters}

\paragraph{Stage~1: State Pretraining (S-PT).}
Stage~1 started from the original Qwen3-14B weights, without an earlier UK Biobank adapter, and instantiated S-PT via supervised fine-tuning across six observational training tasks organized under three task families: state completion (clinical history completion and same-visit laboratory completion), future prediction (365-day clinical future prediction and repeat-assessment biochemical panel generation), and evidence updating (day-90 clinical updating and repeat-assessment biochemical updating). For each clinical training participant and epoch, a task was sampled in the ratio 2:2:2:1 across clinical future prediction, clinical history completion, day-90 clinical updating, and same-visit laboratory completion, respectively. Clinical tasks selected diagnosis or medication targets with equal probability; updating selected the before- and after-evidence conditions with equal probability. Each epoch also included one example from each of the 11,786 longitudinal training participants, allocated with equal probability to unconditional repeat-panel generation or generation updated with current-visit evidence (equally across urea plus creatinine, glucose, or ALT). This yielded 32,302 examples per epoch across the six observational tasks. Prior prescriptions were treated as observational patient history and disclosed laboratory values as additional observations within S-PT; controlled comparisons across trial-assigned drug regimens are reserved for the proposed C-SFT extension.

Examples from all six tasks were jointly shuffled into minibatches. The objective was answer-only autoregressive cross-entropy, averaged over answer tokens within each example and then over examples; the prompt contributed no direct token loss. Checkpoints were selected using the unweighted mean validation loss across the six tasks on the tuning partitions. Stage~1 completed three epochs and 2,982 optimizer updates on four A100 GPUs, yielding the S-PT checkpoint whose selected adapter is the ancestor of both the scenario-aligned S-PT reference and the final model.

\paragraph{Stage~2: Scenario Output Alignment (label-free format adaptation).}
Before outcome-based optimization, the frozen S-PT checkpoint was adapted to emit an eight-scenario matrix using 256 prompts from 128 UK Biobank training participants. Eight independent predictions from the frozen S-PT teacher were grouped into one matrix per prompt. This stage used only the teacher's predictions, without observed hidden outcomes, and completed four passes over these examples. The resulting checkpoint initialized the Stage~3 policy and remained frozen as the scenario-aligned S-PT reference.

\paragraph{Stage~3: Outcome-Based Distribution Optimization (GRPO).}
Stage~3 used 4,096 UK Biobank training participants and 8,192 prompts: one panel-completion prompt and one post-evidence prompt per participant. Post-evidence tasks were balanced across urea-to-creatinine, ALT-to-AST, and glucose-to-HbA1c prediction. For a valid response, the composite score and reward were
\begin{equation}
    S = 0.7\,\overline{\mathrm{CRPS}}_{\mathrm{emp}} + 0.3\,\mathrm{ES}_{\mathrm{norm,emp}}, \qquad r = -S.
    \label{eq:grpo_reward}
\end{equation}
Within each four-response group, an invalid response received reward $-L$, where $L = \max\{50,\; 5 + \max_{j \in \mathcal{V}} S_j\}$ and $\mathcal{V}$ denotes valid responses ($L = 50$ when none was valid). Rewards were centered within each prompt group and divided by the root mean square of centered rewards across the global rollout batch, with $10^{-4}$ added to the denominator. Each newly sampled batch received one clipped GRPO policy-gradient update with a KL penalty toward the fixed scenario-aligned S-PT reference. Training ran for 512 updates on eight A100 GPUs, yielding the final model. Checkpoints were assessed every 128 steps using 128 fixed prompts from a fixed subset of 64 participants drawn from the 256-participant Stage~3 tuning pool. No MIMIC-IV outcome was used for checkpoint selection.

\paragraph{HGB comparator.}
The histogram gradient boosting (HGB) comparator used the same 20,516 clinical training participants and retained observations. Features combined 16 baseline biochemical values, three demographic/horizon variables, four summaries for each of the 1,126 history-vocabulary entries (total count, 90-day count, 365-day count, and scaled recency), and six source counts, giving 4,529 features. Future, pre-update, and post-update examples were concatenated into 61,548 training rows. A separate classifier was fitted for each of the 128 targets, with task-specific masks supplied as sample weights. Hyperparameters were fixed rather than selected on the evaluation cohorts. HGB served solely as a comparator for clinical forecasting and updating and did not provide Qwen training targets. Full hyperparameters are summarized in Table~\ref{tab:hyperparameters}.

\begin{table}[htbp]
\centering
\small
\setlength{\tabcolsep}{4pt}
\renewcommand{\arraystretch}{1.13}
\caption{Model adaptation, comparator, and decoding settings. All runs used seed~42; GRPO operated in direct-generation mode without a reasoning trace.}
\label{tab:hyperparameters}
\begin{tabularx}{\textwidth}{
  @{}>{\raggedright\arraybackslash}p{2.7cm}
  >{\raggedright\arraybackslash}p{3.0cm}
  >{\raggedright\arraybackslash}X@{}
}
\toprule
Component & Hyperparameter & Value / setting \\
\midrule
Stage 1: State Pretraining (S-PT)
& Backbone / adaptation & Qwen3-14B; LoRA rank 32, $\alpha=64$, dropout 0; base weights frozen \\
& LoRA targets & \texttt{q\_proj}, \texttt{k\_proj}, \texttt{v\_proj}, \texttt{o\_proj}, \texttt{gate\_proj}, \texttt{up\_proj}, \texttt{down\_proj}; 128,450,560 trainable parameters \\
& Clinical task sampling & $2:2:2:1$ (future / history completion / day-90 updating / same-visit lab completion); longitudinal examples added separately \\
& Optimizer & AdamW; weight decay 0.01; gradient norm clipped at 1.0 \\
& Learning rate & Peak $2\times 10^{-5}$; 5\% linear warm-up (149 steps), cosine decay toward $2\times 10^{-6}$ \\
& Batch / duration & Global batch 32 (microbatch 1, 4 GPUs, grad.\ accum.\ 8); 3 epochs, 2,982 updates \\
& Sequence budget & Max 6,144 tokens, with 256 tokens reserved for the answer \\
& Precision / selection & \texttt{bfloat16} base, \texttt{float32} LoRA weights; equal-task validation mean NLL \\
\addlinespace[4pt]
Stage 2: Scenario Output Alignment (Scenario-aligned S-PT ref.)
& Training examples & 256 prompts from 128 training participants; 8 frozen S-PT predictions per prompt \\
& Optimization & Same LoRA modules; AdamW, LR $10^{-5}$, weight decay 0.01; global batch 16; 4 passes, 64 updates; 8 GPUs \\
\addlinespace[4pt]
Stage 3: Outcome-Based Distribution Optimization (GRPO)
& Training set & 4,096 participants; 8,192 prompts (equal panel and post-evidence prompts) \\
& Score / format penalty & $0.7$ empirical mean CRPS $+ 0.3$ normalized empirical energy score; invalid-response loss $L$ as defined in Eq.~\eqref{eq:grpo_reward} \\
& Group / global batch & $G=4$ responses per prompt; 16 prompts and 64 responses per update; 8 scenarios per response \\
& Policy objective & KL coefficient $\beta=0.02$; ratio clipping $\epsilon=0.2$; one update per newly sampled batch \\
& Optimization & AdamW, peak LR $5\times 10^{-6}$; 16-step linear warm-up, cosine decay toward $10^{-6}$; weight decay 0.01; grad.\ clip 1.0; 512 updates \\
& Prompt / answer budget & Max prompt 1,536 tokens; answer budget 1,024 tokens; direct-generation mode \\
\addlinespace[4pt]
Decoding
& Shared sampling & Temperature 1, $\text{top-}p = 1$; no top-$k$ truncation \\
& Independent interface & Grammar-constrained arrays; 8 clinical or 16 biochemical generations per input \\
& Native interface & Unconstrained matrix generation; two eight-scenario responses per evaluation input \\
\addlinespace[4pt]
HGB comparator
& Implementation & \texttt{scikit-learn} \texttt{HistGradientBoostingClassifier}; one classifier per target \\
& Fixed settings & LR 0.1; 80 iterations; 15 leaves; max depth 4; min leaf size 50; $L_2$ reg.\ 5; early stopping disabled \\
& Training matrix & 20,516 participants; 61,548 task rows; 4,529 features; 128 binary targets \\
\bottomrule
\end{tabularx}
\end{table}

\subsection{Scoring rules and bootstrap inference}
\label{app:scoring_bootstrap}

Let $\mathbf{y} = (y_1, \dots, y_D)$ denote observed values of the $D$ masked analytes after log standardization and division by $\tau_k$, and let $\{\hat{\mathbf{y}}^{(1)}, \dots, \hat{\mathbf{y}}^{(M)}\}$ denote the generated ensemble on the same scale. Empirical and fair CRPS for analyte $d$ were
\begin{align}
  \mathrm{CRPS}_{\mathrm{emp}}
  &= \frac{1}{M}\sum_{m=1}^{M}\left|\hat{y}_d^{(m)} - y_d\right|
- \frac{1}{2M^2}\sum_{m=1}^{M}\sum_{m'=1}^{M}\left|\hat{y}_d^{(m)} - \hat{y}_d^{(m')}\right|,
  \label{eq:crps_emp} \\
  \mathrm{CRPS}_{\mathrm{fair}}
  &= \frac{1}{M}\sum_{m=1}^{M}\left|\hat{y}_d^{(m)} - y_d\right|
- \frac{1}{2M(M-1)}\sum_{m=1}^{M}\sum_{m'=1}^{M}\left|\hat{y}_d^{(m)} - \hat{y}_d^{(m')}\right|.
  \label{eq:crps_fair}
\end{align}
The dimension-normalized energy score was
\begin{equation}
  \mathrm{ES}_{\mathrm{norm}}
  = \frac{1}{\sqrt{D}}\left(
      \frac{1}{M}\sum_{m=1}^{M}\left\|\hat{\mathbf{y}}^{(m)} - \mathbf{y}\right\|_2
- \frac{1}{2c_M}\sum_{m=1}^{M}\sum_{m'=1}^{M}\left\|\hat{\mathbf{y}}^{(m)} - \hat{\mathbf{y}}^{(m')}\right\|_2
    \right),
  \label{eq:es_norm}
\end{equation}
where $c_M = M(M-1)$ for the independent-draw fair score and $c_M = M^2$ for the empirical score. Normalization used $\sqrt{D}$ rather than $D$. Independent biochemical evaluation used $M=16$; native evaluation used $M=8$ within each response and averaged the two response-level scores per participant.

Overall biochemical macro CRPS first averaged available participant-level scores within each analyte and then averaged across analytes, whereas energy scores were averaged across participants. The clinical subgroup figures instead used the mean CRPS over each participant's masked analytes as the participant-level endpoint, followed by averaging within each subgroup, distinguishing fixed-assay macro averaging from participant averaging when masked targets differ across participants. Evidence-update comparisons scored the same hidden target before and after disclosure; revealed measurements did not contribute to the updating score.

Clinical AUROC and AP used unmodified predicted probabilities macro-averaged over eligible target categories. Brier scores likewise used unmodified probabilities; only logarithmic loss clipped probabilities to $[10^{-7}, 1-10^{-7}]$. Binary outcomes represented whether a category was recorded in the specified window.

For interval diagnostics, the 5th and 95th percentiles were computed using NumPy's linear-interpolation quantile rule (interpolating ordered samples at index $(M-1)q$). Interval width was $q_{0.95} - q_{0.05}$ on the scoring scale, and coverage was the indicator that the observed value lay within those bounds. Native response-level values were first averaged within participant and then summarized using the same analyte or participant aggregation as the corresponding analysis. As a reference, for $M$ independent draws and an independent observation from the same continuous distribution, the expected coverage of the full sample range is $(M-1)/(M+1)$ (i.e., $7/9$ for $M=8$); because the eight scenarios generated jointly within a native response are not independent draws, this identity was not treated as their calibration ceiling, and coverage was reported alongside interval width and proper scoring-rule performance.

All model and evidence comparisons were paired by participant before rounding. Percentile bootstrap confidence intervals resampled participants with replacement, preserving their full vector of assays, categories, and responses. The original UK Biobank S-PT evaluation used 1,000 resamples for clinical, biochemical, and evidence-update comparisons, whereas MIMIC-IV transfer comparisons, Stage~3 comparisons, expanded repeat-assessment comparisons, and clinical subgroup analyses used 2,000 resamples (seed~42 fixed throughout). Macro metrics were recomputed within each resample with their corresponding observation masks. In the subgroup figures, gains were defined as reference loss minus updated-model loss so that positive values indicate improvement.

\section{Detailed Stage 3 Quantitative Results and External Subgroup Updating}
\label{app:grpo_details}

Figure~\ref{fig:grpo_performance} compares the final model with the fixed scenario-aligned S-PT reference under the matched eight-scenario protocol in UK Biobank and external MIMIC-IV cohort~2 ($n=512$ per cohort). Table~\ref{tab:grpo_performance} gives the full estimates. Panel~(a) pairs differences in distributional scores and their 95\% participant-level bootstrap confidence intervals with the width and observed coverage of the predictive intervals in each care setting. A lower score can coexist with low coverage when the observed inpatient values extend beyond the generated scenarios. Panel~(b) reports CRPS before and after disclosure across all five biochemical evidence-updating tasks.

\begin{table}[t]
\centering
\small
\setlength{\tabcolsep}{3pt}
\renewcommand{\arraystretch}{1.14}
\caption{\textbf{Effects of the final model versus the fixed scenario-aligned S-PT reference (aligned S-PT ref.) using joint multi-scenario predictions ($M=8$, $n=512$ per cohort).} Panel~(a) reports panel-completion scores ($\Delta = \text{final model} - \text{aligned S-PT ref.}$, computed before rounding) with 95\% participant-level bootstrap CIs, alongside point estimates of 5th--95th percentile coverage and standardized interval width macro-averaged across assays (16 analytes in UKB and 8 in MIMIC-IV cohort~2). Panel~(b) reports target-specific CRPS before and after evidence disclosure with within-model updates ($\Delta = \text{After} - \text{Before}$). Bold values denote the lower score (post-disclosure CRPS in Panel~b).}
\label{tab:grpo_performance}

\vspace{4pt}
\parbox{\textwidth}{\textbf{(a) Biochemical panel completion and interval calibration}}\\[2pt]
\begin{tabular*}{\textwidth}{@{\extracolsep{\fill}}llcccc@{}}
\toprule
Cohort
& Metric
& Aligned S-PT ref.
& Final model
& $\Delta$
& 95\% CI \\
\midrule
UKB
& CRPS $\downarrow$
& 0.7067 & \textbf{0.6674} & $-0.0393$ & $[-0.0474,-0.0317]$ \\
& Energy score $\downarrow$
& 0.8956 & \textbf{0.8480} & $-0.0476$ & $[-0.0582,-0.0377]$ \\
& Coverage (\%)
& 68.28 & 67.48 & $-0.80$ & -- \\
& Interval width
& 2.4535 & 2.2512 & $-0.2023$ & -- \\

\addlinespace
MIMIC-IV cohort 2
& CRPS $\downarrow$
& 1.9611 & \textbf{1.9040} & $-0.0570$ & $[-0.0805,-0.0348]$ \\
& Energy score $\downarrow$
& 2.3898 & \textbf{2.3281} & $-0.0617$ & $[-0.0914,-0.0336]$ \\
& Coverage (\%)
& 44.75 & 43.78 & $-0.97$ & -- \\
& Interval width
& 3.0039 & 2.8234 & $-0.1805$ & -- \\
\bottomrule
\end{tabular*}

\vspace{10pt}
\parbox{\textwidth}{\textbf{(b) Biochemical evidence updating (target-specific CRPS $\downarrow$)}}\\[2pt]
\begin{tabularx}{\textwidth}{
  @{}>{\raggedright\arraybackslash}X
  >{\centering\arraybackslash}p{1.20cm}
  >{\centering\arraybackslash}p{1.20cm}
  >{\centering\arraybackslash}p{1.35cm}
  p{0.16cm}
  >{\centering\arraybackslash}p{1.20cm}
  >{\centering\arraybackslash}p{1.20cm}
  >{\centering\arraybackslash}p{1.35cm}@{}
}
\toprule
& \multicolumn{3}{c}{Aligned S-PT ref.}
&
& \multicolumn{3}{c}{Final model} \\
\cmidrule{2-4}
\cmidrule{6-8}
Evidence $\rightarrow$ target
& Before
& After
& $\Delta$
&
& Before
& After
& $\Delta$ \\
\midrule
\multicolumn{8}{@{}l}{\textit{UKB same-visit updating ($n=512$)}} \\
\addlinespace[2pt]
Urea $\rightarrow$ creatinine
& 0.7972 & 0.7499 & $-0.0473$ & & 0.6855 & \textbf{0.6547} & $-0.0308$ \\

ALT $\rightarrow$ AST
& 0.6362 & 0.5133 & $-0.1229$ & & 0.6139 & \textbf{0.4569} & $-0.1570$ \\

Glucose $\rightarrow$ HbA1c
& 0.8118 & 0.7792 & $-0.0326$ & & 0.7542 & \textbf{0.7073} & $-0.0469$ \\

\addlinespace
\multicolumn{8}{@{}l}{\textit{MIMIC-IV cohort 2 updating ($n=512$)}} \\
\addlinespace[2pt]
Urea $\rightarrow$ creatinine
& 2.4700 & 2.2335 & $-0.2365$ & & 2.3586 & \textbf{1.6393} & $-0.7193$ \\

ALT $\rightarrow$ AST
& 2.4680 & 1.5524 & $-0.9156$ & & 2.4420 & \textbf{1.3972} & $-1.0448$ \\
\bottomrule
\end{tabularx}
\end{table}

\begin{figure}[t]
  \centering
  \includegraphics[width=\textwidth]{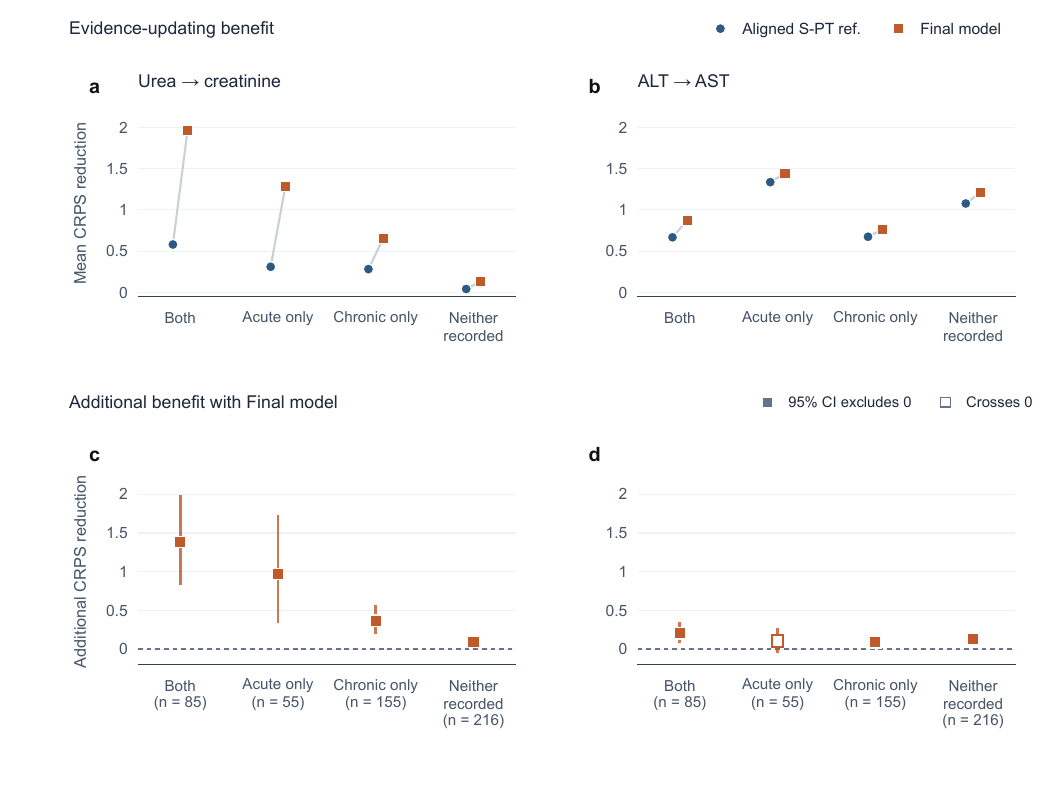}
  \caption{\textbf{Stratified biochemical evidence updating in MIMIC-IV cohort~2 using joint multi-scenario predictions ($M=8$).} Analyses include $n=511$ classifiable admissions of 512, excluding one admission without matched ICD diagnosis records. \textbf{a, b}, Mean within-patient CRPS reduction after evidence disclosure for the scenario-aligned S-PT reference (blue circles) and the final model (orange squares) on kidney (\textbf{a}) and liver (\textbf{b}) updating. \textbf{c, d}, Paired difference in updating benefit (final model minus scenario-aligned S-PT reference) with 95\% participant-level bootstrap confidence intervals. Positive values indicate larger updating gains under the final model.}
  \label{fig:evidence_update_subgroups}
\end{figure}

To further complement the task-level subgroup comparisons in Fig.~\ref{fig:subgroup_stage_gains}, we decomposed biochemical evidence updating in MIMIC-IV cohort~2 into within-patient updating benefit (pre-disclosure minus post-disclosure CRPS) and evaluated the paired difference in updating benefit between the final model and the scenario-aligned S-PT reference under the same eight-scenario joint-output protocol (Fig.~\ref{fig:evidence_update_subgroups}).

In kidney updating (urea to creatinine; Fig.~\ref{fig:evidence_update_subgroups}a,c), disclosing urea reduced creatinine CRPS for both models across clinical strata, with substantially larger reductions under the final model. The paired additional updating benefit of the final model over the scenario-aligned S-PT reference (Fig.~\ref{fig:evidence_update_subgroups}c) had 95\% bootstrap confidence intervals excluding zero in all four subgroups, increasing monotonically from admissions with neither condition recorded to chronic-only, acute-only, and combined chronic-and-acute admissions. These stratified results indicate that the larger aggregate renal updating reduction under the final model (0.7193 vs.\ 0.2365) is driven primarily by acute and acute-on-chronic hospital presentations rather than by unperturbed admissions alone.

In liver updating (ALT to AST; Fig.~\ref{fig:evidence_update_subgroups}b,d), disclosing ALT substantially lowered AST CRPS for both models across all strata, with the largest absolute reductions occurring in acute-only admissions and admissions without recorded subgroup diagnoses. Compared with the renal task, the incremental updating benefit from the final model over the scenario-aligned S-PT reference was smaller and more uniform across subgroups (Fig.~\ref{fig:evidence_update_subgroups}d): 95\% confidence intervals excluded zero in the chronic-only, combined, and neither-recorded strata, while crossing zero in the smaller acute-only subgroup ($n=55$). Together, these analyses clarify how Stage~3 distributional refinement translates into conditional evidence-updating gains across acute and chronic inpatient subgroups.

\section{Day-90 Clinical Evidence Updating}
\label{app:clinical_updating}

To evaluate whether clinical models revise longitudinal risk forecasts in response to newly accrued records, we tested day-90 evidence updating on the 1,024 UK Biobank development participants (Table~\ref{tab:clinical_updating}). Under both pre-update and post-update conditions, each model predicted diagnosis and medication category occurrence over days 91--365, with the post-update condition additionally disclosing records newly accrued during days 1--90. For each participant, scoring excluded categories already observed during the first 90 days. Thus a newly recorded prescription could contribute to the updated history, but an ensuing record of the same category could not earn credit in this comparison. The analysis evaluated the information in the newly observed record as a whole.

Because most newly occurring categories over days 91--365 are rare and persistence is excluded, absolute score shifts are small in magnitude. Across models, the S-PT checkpoint achieved the lowest logarithmic loss and Brier score both before and after updating, and was the only model whose reduction in logarithmic loss had a 95\% confidence interval excluding zero ($\Delta=-0.402\times10^{-3}$, 95\% CI $[-0.635,-0.170]\times10^{-3}$). Its Brier score shift was also negative, with a 95\% confidence interval spanning zero ($\Delta=-0.038\times10^{-3}$, 95\% CI $[-0.090,0.021]\times10^{-3}$), consistent with the lower sensitivity of squared error relative to logarithmic loss for calibrated probability revisions on low-prevalence events. By contrast, HGB exhibited smaller changes whose 95\% confidence intervals spanned zero on both metrics ($\Delta=-0.111\times10^{-3}$ for logarithmic loss; $-0.008\times10^{-3}$ for Brier score), and unadapted Qwen3-14B showed small upward shifts with intervals likewise spanning zero after incorporating the 90-day records.

\begin{table}[t]
\centering
\small
\setlength{\tabcolsep}{4pt}
\renewcommand{\arraystretch}{1.15}
\caption{Day-90 clinical evidence updating over days 91--365 on UK Biobank ($n=1{,}024$), excluding categories already observed during days 1--90. Paired changes $\Delta = \mathrm{After} - \mathrm{Before}$ (computed before rounding) and two-sided 95\% participant-level bootstrap confidence intervals (1,000 resamples) are scaled by $10^{-3}$; negative values denote improvement, and bold values mark the lowest post-update loss.}
\label{tab:clinical_updating}

\begin{tabular*}{\textwidth}{@{\extracolsep{\fill}}llcccc@{}}
\toprule
Model
& Metric
& Before
& After
& $\Delta\ (\times 10^{-3})$
& 95\% CI ($\times 10^{-3}$) \\
\midrule
Unadapted Qwen3-14B
& Log loss $\downarrow$ & 0.23130 & 0.23353 & $+2.222$ & $[-0.753,5.125]$ \\
& Brier $\downarrow$    & 0.02730 & 0.02759 & $+0.292$ & $[-0.064,0.645]$ \\

\addlinespace[3pt]
HGB
& Log loss $\downarrow$ & 0.05868 & 0.05857 & $-0.111$ & $[-0.237,0.017]$ \\
& Brier $\downarrow$    & 0.01273 & 0.01272 & $-0.008$ & $[-0.034,0.016]$ \\

\addlinespace[3pt]
S-PT
& Log loss $\downarrow$ & 0.05767 & \textbf{0.05727} & $-0.402$ & $[-0.635,-0.170]$ \\
& Brier $\downarrow$    & 0.01261 & \textbf{0.01258} & $-0.038$ & $[-0.090,0.021]$ \\
\bottomrule
\end{tabular*}
\end{table}

\begin{table}[t]
\centering
\small
\setlength{\tabcolsep}{4pt}
\renewcommand{\arraystretch}{1.15}
\caption{Retention after Stage~3 on forecasting tasks excluded from the GRPO objective ($n=256$ UK Biobank development participants per task). Both models were evaluated under the original independent-generation interfaces: eight ancestral samples across 118 eligible categories for 365-day clinical records, and 16 independent generations with fair ensemble scoring for repeat-assessment 16-analyte panels. Aligned S-PT ref.\ denotes the scenario-aligned S-PT reference.}
\label{tab:grpo_retention}

\begin{tabularx}{\textwidth}{
  @{}>{\raggedright\arraybackslash}X
  l
  >{\centering\arraybackslash}p{2.2cm}
  >{\centering\arraybackslash}p{2.2cm}@{}
}
\toprule
Retention task
& Metric
& Aligned S-PT ref.
& Final model \\
\midrule
Future clinical records
& Macro AUROC $\uparrow$ & 0.82657 & 0.82653 \\
& Macro AP $\uparrow$    & 0.37577 & 0.37657 \\
& Log loss $\downarrow$  & 0.07082 & 0.07659 \\
& Brier $\downarrow$     & 0.01547 & 0.01702 \\

\addlinespace
Future 16-analyte panel
& CRPS $\downarrow$         & 0.5083 & 0.5130 \\
& Energy score $\downarrow$ & 0.6444 & 0.6502 \\
\bottomrule
\end{tabularx}
\end{table}

\section{Retention After Stage~3 and Expanded Repeat-Assessment Diagnostics}
\label{app:grpo_retention}

Stage~3 optimized a distribution over same-visit biochemical panels. We therefore examined whether that optimization affected the ability to forecast which clinical categories would be recorded during follow-up and to forecast measured laboratory values at the return visit. Table~\ref{tab:grpo_retention} first summarizes paired point estimates between the scenario-aligned S-PT reference and the final model on held-out UK Biobank development subsets ($n=256$ per task) under the original independent-generation interfaces. On 365-day clinical forecasting across 118 eligible categories, discrimination remained virtually unchanged (macro AUROC 0.82657 vs.\ 0.82653; macro AP 0.37577 vs.\ 0.37657), whereas probability loss increased modestly (logarithmic loss 0.07082 to 0.07659; Brier score 0.01547 to 0.01702). On repeat-assessment 16-analyte biochemical forecasting, the final model showed a small increase in both CRPS (0.5083 to 0.5130) and fair energy score (0.6444 to 0.6502).

\begin{figure}[t]
  \centering
  \includegraphics[width=\textwidth]{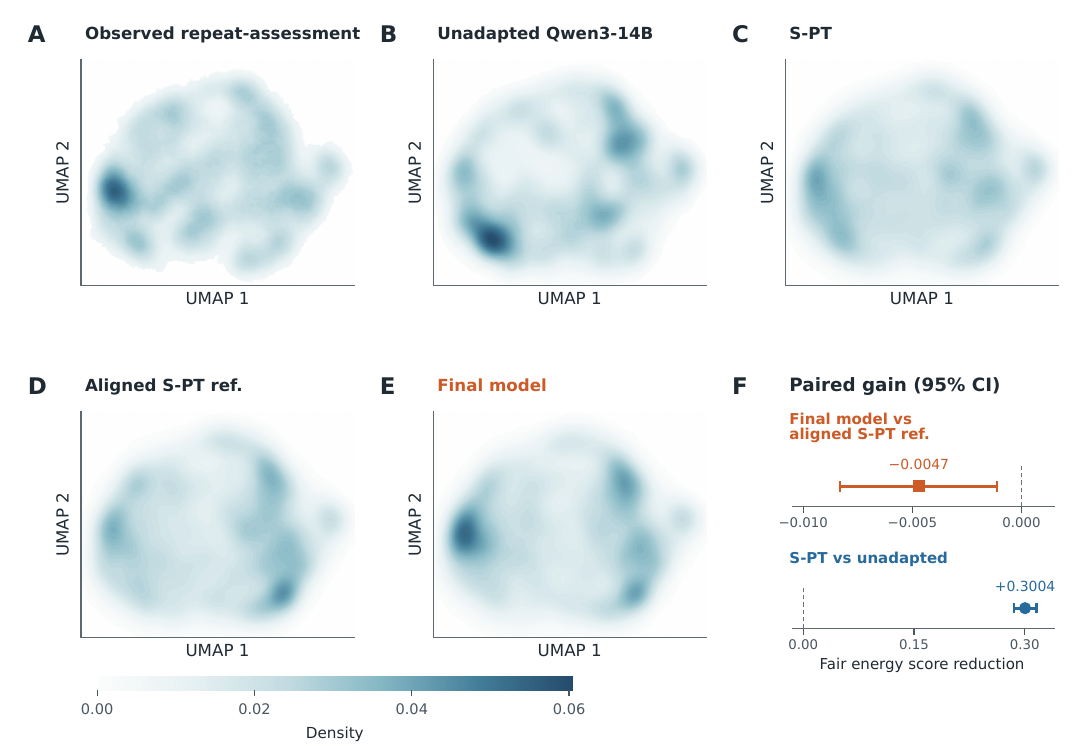}
  \caption{Expanded repeat-assessment generation geometry and paired retention gains on UK Biobank ($n=795$, 16 independent draws per patient). \textbf{A--E}, Patient-weighted density on a fixed UMAP projection of observed and generated 16-analyte panels under a shared density scale; aligned S-PT ref.\ denotes the scenario-aligned S-PT reference. \textbf{F}, Paired patient-conditioned fair energy score reduction (with 95\% bootstrap confidence intervals on separate horizontal scales); positive values indicate improvement.}
  \label{fig:retention_geometry}
\end{figure}

A model can reproduce the overall distribution of repeat panels while predicting less well for individual participants. To characterize this biochemical retention trade-off across the full repeat-assessment cohort ($n=795$, 16 independent draws per patient), we further compared population-level panel geometry and patient-conditioned joint forecasting across all four models (Fig.~\ref{fig:retention_geometry}). Relative to unadapted Qwen3-14B, the S-PT checkpoint substantially improved patient-conditioned joint generation (fair energy score reduction $+0.3004$, 95\% CI $[+0.2851,+0.3159]$) and aligned the generated population density much more closely with observed repeat-assessment panels on the fixed UMAP projection (Fig.~\ref{fig:retention_geometry}A--C,F). Consistent with the $n=256$ subset, the final model exhibited a small but statistically significant regression in fair energy score relative to the scenario-aligned S-PT reference ($-0.0047$, 95\% CI $[-0.0083,-0.0011]$) when queried outside its eight-scenario joint training interface; however, this offset accounts for less than 2\% of the Stage~1 S-PT gain (note the separate horizontal scales in Fig.~\ref{fig:retention_geometry}F), and the final model preserved broad multimodal coverage closely matching the observed repeat-assessment density without mode collapse (Fig.~\ref{fig:retention_geometry}A,D,E).

\section{Patient-Level Examples of Renal Evidence Updating}

\begin{figure*}[t]
\centering
\includegraphics[width=\textwidth]{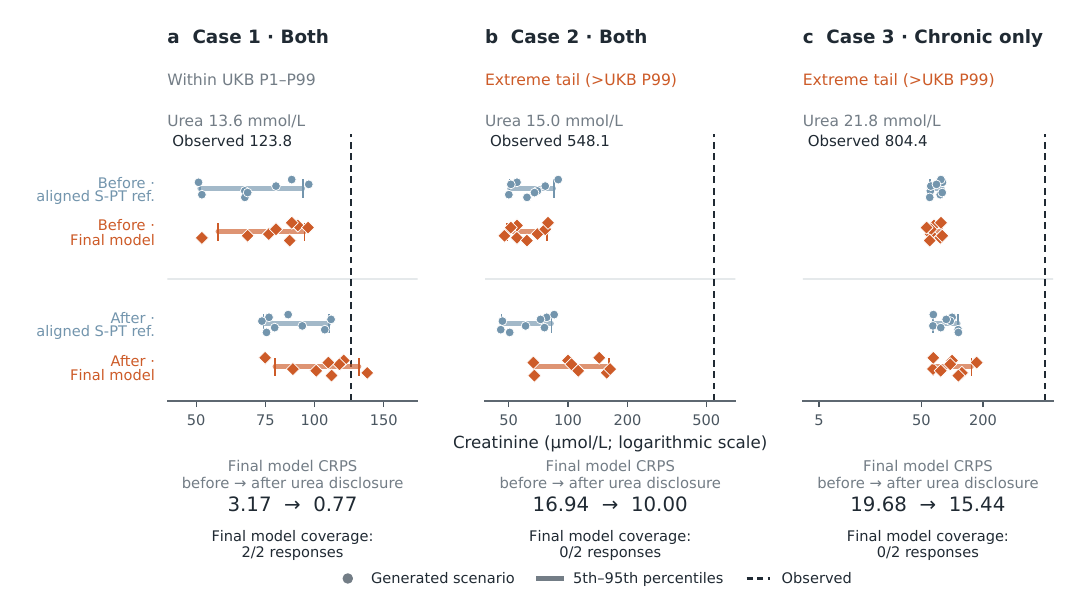}
\caption{\textbf{Patient-level renal evidence updating in MIMIC-IV cohort 2.} Eight-scenario creatinine predictions (points) and 5th--95th percentile intervals (bars) before and after urea disclosure for the scenario-aligned S-PT reference (aligned S-PT ref.) and the final model, plotted on a logarithmic scale against observed creatinine (dashed line). \textbf{a}, Moderate elevation within the UK Biobank P1--P99 range. \textbf{b}, \textbf{c}, Extreme renal failure above the UK Biobank P99 threshold.}
\label{fig:renal_cases}
\end{figure*}

Fig.~\ref{fig:renal_cases} examines three MIMIC-IV cohort~2 patients spanning moderate creatinine elevation to extreme renal failure. In Case~1 (within UK Biobank P1--P99, observed creatinine $123.8\,\mu\mathrm{mol/L}$), disclosing urea ($13.6\,\mathrm{mmol/L}$) shifted the final model's ensemble onto the observed value, lowering CRPS from 3.17 to 0.77 with full coverage ($2/2$ responses). In Cases~2 and~3 (above UK Biobank P99, observed creatinine $548.1$ and $804.4\,\mu\mathrm{mol/L}$), disclosing urea ($15.0$ and $21.8\,\mathrm{mmol/L}$) still shifted predictions in the correct direction and lowered CRPS (16.94 to 10.00 and 19.68 to 15.44), although intervals remained below the extreme inpatient tail ($0/2$ responses).

\section{Compute Resources and Data Governance}

\paragraph{Compute summary.}
Stage~1 (State Pretraining, S-PT; supervised fine-tuning) was performed on four NVIDIA A100 GPUs for three epochs (2,982 optimizer updates). Stage~2 (Scenario Output Alignment; 64 updates) and Stage~3 (Outcome-Based Distribution Optimization; 512 GRPO updates) were performed on eight NVIDIA A100 GPUs. All models were trained with frozen bfloat16 base weights and float32 LoRA adapters.

\paragraph{Data access and ethics.}
This study used de-identified retrospective records from UK Biobank and MIMIC-IV version~3.1 accessed under their respective data use agreements. No patient re-identification was attempted, and all analyses were conducted within approved secure environments.



\end{document}